\documentclass{article}
\usepackage[T1]{fontenc}
\IfFileExists{type1ec.sty}{\usepackage{microtype}}{\usepackage[expansion=false]{microtype}}
\usepackage{graphicx,booktabs,siunitx,adjustbox}
\usepackage{hyperref}
\PassOptionsToPackage{noend}{algorithmic}
\usepackage[preprint]{icml2027}
\usepackage{centernot}
\hypersetup{allcolors=black,citecolor=mydarkblue,pdfsubject={Preprint}}
\usepackage{subcaption}

\usepackage{amsmath,amssymb,mathtools,amsthm}
\usepackage[T1]{sansmath}
\IfFileExists{tgheros.sty}{%
  \usepackage{tgheros}%
  \SetMathAlphabet{\mathsfsl}{sans}{T1}{qhv}{m}{it}%
  \SetMathAlphabet{\mathsfsl}{normal}{T1}{qhv}{m}{it}%
}{}
\newcommand{\figurefont}{\sffamily\sansmath}
\usepackage{tikz}
\usetikzlibrary{arrows.meta,positioning,calc,fit,backgrounds}
\usepackage{aliascnt}
\usepackage[capitalize]{cleveref}
\usepackage{refcount}

\newcommand{\An}{\mathit{An}}
\newcommand{\De}{\mathit{De}}
\newcommand{\Pa}{\mathit{Pa}}
\newcommand{\Sp}{\mathit{Sp}}
\newcommand{\Var}{\operatorname{Var}}

\newcommand{\E}{\mathbb{E}}

\newcommand{\ind}{\mathbf{1}}
\newcommand{\gG}{{\mathcal G}}%
\newcommand{\gD}{{\mathcal D}}%
\newcommand{\gH}{{\mathcal H}}%
\makeatletter\newcommand{\linelabel}[1]{\protected@edef\@currentlabel{\arabic{ALC@line}}\label{#1}}\makeatother%
\newcommand{\bA}{{\mathbf A}}%
\newcommand{\ba}{{\mathbf a}}%
\newcommand{\bV}{{\mathbf V}}%
\newcommand{\bN}{{\mathbf N}}%
\newcommand{\bF}{{\mathbf F}}%
\newcommand{\bB}{{\mathbf B}}%
\newcommand{\bW}{{\mathbf W}}%
\newcommand{\bL}{{\mathbf L}}%
\newcommand{\bC}{{\mathbf C}}%
\newcommand{\bZ}{{\mathbf Z}}%
\newcommand{\bQ}{{\mathbf Q}}%
\newcommand{\bS}{{\mathbf S}}%
\newcommand{\bK}{{\mathbf K}}%
\newcommand{\bM}{{\mathbf M}}%
\newcommand{\bP}{{\mathbf P}}%
\newcommand{\bR}{{\mathbf R}}%
\newcommand{\bT}{{\mathbf T}}%
\newcommand{\bD}{{\mathbf D}}%
\newcommand{\bE}{{\mathbf E}}%
\newcommand{\bO}{{\mathbf O}}%
\newcommand{\Or}{\mathbf{O}_R}%
\newcommand{\Os}{\mathbf{O}_S}%
\newcommand{\Zc}{\mathcal Z}%
\newcommand{\Pc}{\mathcal P}%
\newcommand{\Uc}{\mathcal U}%
\newcommand{\Ec}{\mathcal E}%
\newcommand{\exampleB}{V_1}%
\newcommand{\exampleC}{V_2}%
\newcommand{\Perp}{\mathrel{\perp\!\!\!\perp}}
\newcommand{\notperp}{\mathrel{\centernot{\Perp}}}
\DeclareMathOperator*{\argmin}{arg\,min}
\DeclareMathOperator*{\argmax}{arg\,max}
\theoremstyle{plain}

\newaliascnt{lemma}{theorem}
\newtheorem{lemma}[lemma]{Lemma}
\aliascntresetthe{lemma}
\newaliascnt{proposition}{theorem}
\newtheorem{proposition}[proposition]{Proposition}
\aliascntresetthe{proposition}
\newaliascnt{corollary}{theorem}
\newtheorem{corollary}[corollary]{Corollary}
\aliascntresetthe{corollary}
\theoremstyle{definition}
\newtheorem{definition}{Definition}
\newtheorem{example}{Example}
\theoremstyle{remark}
\newaliascnt{remark}{theorem}

\aliascntresetthe{remark}
\newtheorem*{remark*}{Remark}%
\usepackage{thmtools} %
\newcommand{\npReferenceName}[3]{%
  \crefname{#1}{#2}{#3}%
  \Crefname{#1}{#2}{#3}}
\npReferenceName{figure}{Fig.}{Figs.}
\npReferenceName{subfigure}{Fig.}{Figs.}
\npReferenceName{equation}{Eq.}{Eqs.}
\npReferenceName{proposition}{Prop.}{Props.}
\npReferenceName{theorem}{Thm.}{Thms.}
\npReferenceName{lemma}{Lem.}{Lems.}
\npReferenceName{corollary}{Cor.}{Cors.}
\npReferenceName{definition}{Def.}{Defs.}
\npReferenceName{section}{Sec.}{Secs.}
\npReferenceName{appendix}{App.}{Apps.}
\npReferenceName{algorithm}{Alg.}{Algs.}
\makeatletter
\renewcommand{\fnum@figure}{Fig.~\thefigure}
\makeatother
\definecolor{optblue}{HTML}{2563EB}
\definecolor{optpale}{HTML}{EFF6FF}
\definecolor{ssrpale}{HTML}{D1FAE5}
\definecolor{failpale}{HTML}{FFF1F2}
\definecolor{ssrgreen}{HTML}{059669}
\definecolor{failred}{HTML}{E11D48}
\newcommand{\npPanel}[2]{{\normalfont\sffamily\small\strut (#1) #2}}
\tikzset{
  np node/.style={circle,draw,fill=white,minimum size=6mm,inner sep=1pt,font=\small},
  np hidden/.style={np node,dashed,fill=black!12},
  np directed/.style={-{Stealth[length=1.6mm]},line width=.55pt},
  np bidirected/.style={{Stealth[length=1.6mm]}-{Stealth[length=1.6mm]},dashed,line width=.55pt}
}
\icmltitlerunning{A Complete Characterization of Uniformly Optimal Nonparametric Adjustment}
\icmlkeywords{Causal inference, covariate adjustment, asymptotic variance, latent variables}
\begin{document}
\twocolumn[
\icmltitle{\texorpdfstring{Uniformly Optimal Nonparametric Adjustment:\\A Complete Graphical Characterization}{Uniformly Optimal Nonparametric Adjustment: A Complete Graphical Characterization}}
\begin{icmlauthorlist}
\icmlauthor{Jungsoo Kim}{snu}
\icmlauthor{Yeo Dong Youn}{snu}
\icmlauthor{Sunghyun Yoo}{snu}
\icmlauthor{Sangyeon Cho}{snu}
\icmlauthor{Sanghack Lee}{snu}
\end{icmlauthorlist}
\icmlaffiliation{snu}{Causality Lab, Seoul National University, Seoul, Republic of Korea}
\icmlcorrespondingauthor{Sanghack Lee}{sanghack@snu.ac.kr}
\vskip 0.3in
]
\printAffiliationsAndNotice{}

\begin{abstract}
{In causal inference with observational data, covariate adjustment is a standard method for estimating how interventions affect outcomes.} Different valid adjustment sets {of covariates} identify the same effect but can yield different asymptotic variances. A valid set is uniformly optimal if it minimizes asymptotic variance among valid sets for every intervention and at every distribution compatible with the causal graph. In fully observed graphs that admit adjustment, the classical O-set is known to be uniformly optimal for least squares in linear causal models and for nonparametric adjustment. Once hidden variables enter the graph, a uniformly optimal set may no longer exist. We show that two graphical conditions developed for an information criterion completely characterize when one exists for joint interventions on multiple finite-valued treatments, with the same uniformly optimal sets under both criteria. When one exists, the adjustment set built from collider paths is the smallest, and the others add to it only variables separated from the treatments given that set.
 Deciding whether a uniformly optimal adjustment set exists is coNP-complete, even with a single treatment. Nevertheless, we give an algorithm that answers this question in time polynomial in the size of the graph and exponential only in the number of hidden variables.
\end{abstract}

\section{Introduction}
\label{sec:introduction}

Observational studies often estimate causal effects from data collected without randomizing treatment. When a causal graph is available, covariate adjustment is the standard tool for estimating them. It regresses the outcome $Y$ on the treatment $A$ and a set $\bZ$ of observed covariates. When $\bZ$ is a valid adjustment set, averaging $\E[Y\mid A=a,\bZ]$ over $\bZ$ identifies the mean outcome under $do(A=a)$. A graph can admit several valid adjustment sets, and the resulting estimators can have different asymptotic variances. Ideally one would choose an adjustment set whose variance is smallest at every compatible distribution. We call such a set \emph{uniformly optimal}.

The search for a uniformly optimal set rests on one principle, which is to choose a set that explains the outcome as well as possible and the treatment as little as possible. For a single treatment $A$ in a causal linear model with a valid adjustment set $\bZ$, the asymptotic variance of the least-squares coefficient of $A$ is $\sigma^2_{YY\cdot A\bZ}/\sigma^2_{AA\cdot\bZ}$, the ratio of the population linear-regression residual variances for $Y$ on $(A,\bZ)$ and for $A$ on $\bZ$ \citep[Prop.~1]{henckel2022}. Similarly, the nonparametric variance (\cref{eq:variance}) averages the conditional outcome variance divided by the propensity and adds the variance of the outcome regression. When all variables are observed, \citet[Thm.~3]{henckel2022} define a valid set called the O-set based on this principle and prove that it has the smallest asymptotic variance among valid sets in linear models. \citet[Thm.~7]{rs2020} establish its nonparametric optimality, and \citet[Prop.~10]{witte2020} characterize it through the forbidden projection.

With hidden variables, the two aims can conflict. In \cref{fig:matched-none}, the outcome $Y$ depends on a hidden variable $U$, and among observed covariates eligible for adjustment, the only one that can carry information about $U$ is ${\exampleC}$, a child of $U$ and ${\exampleB}$. The problem is that conditioning on ${\exampleC}$ can make its parents ${\exampleB}$ and $U$ dependent, opening a non-causal path from $A$ to $Y$ through ${\exampleB}$ and potentially biasing the estimate. One must therefore adjust for ${\exampleB}$ as well, and ${\exampleB}$ is a parent of the treatment. Compared with the empty set, the set $\{{\exampleB},{\exampleC}\}$ thus explains the outcome better but also the treatment. Which set has smaller variance depends on the distribution, so no uniformly optimal set exists. In \cref{fig:matched-equal,fig:matched-differ,fig:matched-joint}, in contrast, one exists although $U$ is hidden, in \subref{fig:matched-joint} with multiple treatments.
With hidden variables, it is thus not obvious at a glance whether a graph has a uniformly optimal set.

\begin{figure*}[t]
\centering
\begingroup
\figurefont\small
\tikzset{
  np node/.append style={minimum size=5.1mm,inner sep=.65pt,font=\fontsize{7.6}{8.6}\selectfont}
}
\captionsetup[subfigure]{hypcap=true}
\newcommand{\npSingleDAG}[1]{%
\begin{tikzpicture}[x=.84cm,y=1.15cm]
\path[use as bounding box] (-.32,-.38) rectangle (3.12,1.76);
\node[np node] (C) at (1.4,1.07) {${\exampleC}$};
\node[np hidden] (U) at (2.8,1.25) {$U$};
\ifnum#1=1
  \coordinate (Bpos) at ($(U.center)!2!(C.center)$);
\else
  \coordinate (Bpos) at (0,1.25);
\fi
\node[np node] (B) at (Bpos) {${\exampleB}$};
\node[np node] (A) at (0,0) {$A$};
\node[np node] (Y) at (2.8,0) {$Y$};
\draw[np directed] (A)--(Y);
\draw[np directed] (B)--(A);
\draw[np directed] (U)--(C);
\draw[np directed] (U)--(Y);
\ifnum#1=1
  \draw[np directed] (C)--(B);
\else
  \draw[np directed] (B)--(C);
\fi
\ifnum#1=2
  \draw[np directed] (B)--(Y);
\fi
\end{tikzpicture}}
\noindent\begin{subfigure}[t]{.20\textwidth}
\centering
\phantomsubcaption\label{fig:matched-none}
{\raggedright\npSingleDAG{0}\par}
\npPanel{\alph{subfigure}}{No optimal set}\par
$\Os=\varnothing,\ \Or=\{{\exampleB},{\exampleC}\}$
\end{subfigure}\hfill%
\begin{subfigure}[t]{.20\textwidth}
\centering
\phantomsubcaption\label{fig:matched-equal}
\npSingleDAG{1}\par
\npPanel{\alph{subfigure}}{$\Os=\Or$ is optimal}\par
$\Os=\Or=\{{\exampleC}\}$
\end{subfigure}\hfill%
\begin{subfigure}[t]{.23\textwidth}
\centering
\phantomsubcaption\label{fig:matched-differ}
\npSingleDAG{2}\par
\npPanel{\alph{subfigure}}{Only $\Or$ is optimal}\par
$\Os=\{{\exampleB}\},\ \Or=\{{\exampleB},{\exampleC}\}$
\end{subfigure}\hfill%
\begin{subfigure}[t]{.29\textwidth}
\centering
\phantomsubcaption\label{fig:matched-joint}
{\raggedleft
\begin{tikzpicture}[x=1cm,y=1.15cm]
\path[use as bounding box] (-.27,-.38) rectangle (3.97,1.76);
\node[np node] (A1) at (0,.7) {$A_1$};
\node[np node] (V1) at (.9,1.4) {$V_1$};
\node[np node] (V2) at (1.9,1.4) {$V_2$};
\node[np node] (A2) at (2.9,1.4) {$A_2$};
\node[np hidden] (U) at (1.7,.7) {$U$};
\node[np node] (P) at (2.7,.7) {$V_4$};
\node[np node] (V3) at (1.9,0) {$V_3$};
\node[np node] (Y) at (3.7,0) {$Y$};
\draw[np directed] (A1)--(V1);
\draw[np directed] (V1)--(V2);
\draw[np directed] (V2)--(A2);
\draw[np directed] (A2)--(Y);
\draw[np directed] (A1)--(V3);
\draw[np directed] (V3)--(Y);
\draw[np directed] (U)--(V2);
\draw[np directed] (U)--(V3);
\draw[np directed] (U)--(P);
\end{tikzpicture}\par}
\npPanel{\alph{subfigure}}{Only $\Or$ is optimal}\par
$\Os=\{V_1,V_2\},\ \Or=\{V_1,V_2,V_4\}$
\end{subfigure}
\endgroup
\caption{Existence of a uniformly optimal set with hidden variables (dashed circles), and agreement of the two constructions. Treatment $A$ (or $\bA=\{A_1,A_2\}$) and outcome $Y$ are observed. \citet{ssr2022} and \citet{runge2021} originally defined their constructions for a single treatment, as in~\subref{fig:matched-none}--\subref{fig:matched-differ}. We consider general joint treatments, as in~\subref{fig:matched-joint}.
\subref{fig:matched-none} is from \citet[Example~5]{rs2020} and \citet[Example~3]{ssr2022}, \subref{fig:matched-equal} and~\subref{fig:matched-differ} modify it, and \subref{fig:matched-joint} modifies \citet[Example~8]{perk2018}.}
\label{fig:matched}
\end{figure*}

For a single treatment and a policy with no covariates, \citet[Thm.~2(1)]{ssr2022}, henceforth SSR, prove that their ancestor-based set $\Os$ is optimal among all valid observed sets when all variables are observed or every observed variable is an ancestor of treatment or outcome. However, these cases are sufficient but not necessary. Their Example~4 gives a policy setting where an optimal set exists in neither case.

Assuming faithfulness and a single treatment, \citet[Thm.~3]{runge2021} gives necessary and sufficient conditions for the existence of a set that uniformly maximizes adjustment information, which rewards information about the outcome given treatment and penalizes information about treatment. His transfer to asymptotic variance assumes that the sets maximizing information and minimizing variance agree at each distribution \citep[Eq.~(8)]{runge2021}. For nonparametric adjustment, the criteria can favor different sets at the same distribution.
Do Runge's two conditions still characterize when a uniformly variance-optimal set exists, not only for a single treatment but for joint interventions?

\begin{table}[t]
\caption{Settings covered by results on optimal adjustment.}
\label{tab:related}
\centering\footnotesize
\setlength{\tabcolsep}{1.6pt}
\begin{adjustbox}{max width=\linewidth}
\begin{tabular}{@{}lccll@{}}
\toprule
Study & Hidden & Joint $\bA$ & Criterion & Existence\\
\midrule
\citet{henckel2022} & & $\checkmark$ & OLS var. & \textcolor{black!62}{Guaranteed}\\
\citet{rs2020} & & $\checkmark$ & NP var. & \textcolor{black!62}{Guaranteed}\\
\citet{ssr2022} & $\checkmark$ & & NP var. & Sufficient\\
\citet{runge2021} & $\checkmark$ & & Info. & Nec.\ \& suff.\\
\noalign{\vskip1.5pt{\color{black!30}\hrule height .4pt}\vskip1.5pt}%
Ours & $\checkmark$ & $\checkmark$ & NP + info. & Nec.\ \& suff.\\
\bottomrule
\end{tabular}
\end{adjustbox}
\par\smallskip
\parbox{\linewidth}{%
{Check marks mean that hidden variables or joint interventions are allowed.}
The existence results assume at least one valid adjustment set.
{OLS means ordinary least squares in a linear causal model and NP means nonparametric adjustment.} Var.\ denotes asymptotic variance, and info.\ denotes
adjustment information. Nec.\ \& suff.\ means necessary and sufficient conditions.}
\end{table}

We show that they do in a setting beyond the scope of these earlier results (see \cref{tab:related}). Our contributions are as follows.
\emph{(i)}~For causal graphs that admit valid adjustment, we prove that Runge's two conditions, extended to joint interventions on multiple treatments, are necessary and sufficient for a uniformly optimal set to exist. If either condition fails, we construct a compatible distribution at which a valid set has smaller asymptotic variance than Runge's set $\Or$. This rules out every candidate because $\Or$ must be optimal whenever any valid set is uniformly optimal (\cref{thm:completeness,thm:common}).
\emph{(ii)}~When an optimum exists, we identify Runge's set $\Or$ as the smallest one, since every other optimum contains it, and characterize all optima by graphical separation. It follows that SSR's set $\Os$ is then uniformly optimal exactly when it equals $\Or$, and that adjustment information selects the same uniformly optimal sets as the asymptotic variance (\cref{thm:construction,thm:common,cor:information}).
\emph{(iii)}~We prove that deciding whether a uniformly optimal adjustment set exists is coNP-complete, even with a single treatment. Nevertheless, we give a hidden-cut algorithm that answers this question in time polynomial in the size of the graph and exponential only in the number of hidden variables (\cref{thm:complexity,sec:correctness}).

\section{Preliminaries}
\label{sec:setting}

Uppercase letters denote individual vertices, bold uppercase letters denote sets, and lowercase letters denote variable values. Calligraphic letters denote graphs, spaces and collections of sets.

We generally follow the notation of \citet{ssr2022} for the full DAG and covariate adjustment, and use a mixed graph on the observed vertices as in \citet{runge2021}. \Cref{tab:notation-comparison} compares the notation of the two papers with ours.

We consider a finite DAG $\gG=(\bV,\bE)$ with observed vertices $\bN\subseteq\bV$ and hidden vertices $\bV\setminus\bN$, which we call the \emph{full DAG}, and its latent projection $\gD$ onto $\bN$ (\cref{app:notation}). The projection is an acyclic directed mixed graph (ADMG) with directed and bidirected edges. Both types may occur on the same pair of vertices.

For a vertex $S$, write $\Pa(S)_{\gG}$, $\An(S)_{\gG}$ and $\De(S)_{\gG}$ for its parents, ancestors and descendants in $\gG$. For a set $\bS$, take the union over its members, for example $\Pa(\bS)_{\gG}=\bigcup_{S\in\bS}\Pa(S)_{\gG}$. Each vertex is its own ancestor and descendant. For a function defined on vertex sets, a vertex argument denotes the corresponding singleton set. A vertex is \emph{ancestral} if it is an ancestor of a treatment in $\bA$ or of $Y$.

For pairwise disjoint vertex sets $\bS$, $\bS'$ and $\bZ$, write $(\bS\Perp\bS'\mid\bZ)_{\gG}$ for $d$-separation of $\bS$ and $\bS'$ given $\bZ$ in $\gG$, and $(\bS\Perp\bS'\mid\bZ)_{\gD}$ for $m$-separation in $\gD$. With a distribution $P$ in place of the graph, the same notation denotes conditional independence under $P$.

\paragraph{Set-up.}
Let $\bA=\{A_1,\ldots,A_k\}$ be a nonempty set of observed treatments and let $Y\notin\bA$ be one observed real-valued outcome. Each $A_i$ has a fixed finite alphabet $\mathcal A_i$ of at least two values. Write $\mathcal A=\prod_{i=1}^k\mathcal A_i$ and, for $\ba\in\mathcal A$, $Y(\ba)$ for the outcome under the joint intervention $do(\bA=\ba)$. Arrows among treatments are allowed. There are no selection variables.

A path from $\bA$ to $Y$ is \emph{proper} if only its first vertex belongs to $\bA$. We assume at least one proper directed path. Let $\bW_{\gG}$ be the vertices after the first vertex on all such paths, including $Y$, and call $\bF_{\gG}=\bA\cup\De(\bW_{\gG})_{\gG}$ the \emph{forbidden set} and $\bF=\bN\cap\bF_{\gG}$ its observed part. The \emph{proper back-door graph} $\gH$ deletes the first arrow of each proper directed path. A set {$\bZ\subseteq\bN\setminus(\bA\cup\{Y\})$} is \emph{valid} if $P(Y(\ba))=\int P(Y\mid\bA=\ba,\bZ=\mathbf z)\,dP(\mathbf z)$ for every $\ba$ and every compatible distribution with $P(\bA=\ba\mid\bZ)>0$ almost surely. By the constructive back-door criterion \citep[Defs.~3--4 and Thm.~1]{zander2019}, a set $\bZ$ is valid if and only if $\bZ\cap\bF=\varnothing$ and $(\bA\Perp Y\mid\bZ)_{\gH}$. We assume that at least one valid set exists.

\paragraph{Nonparametric model and variance.}
The common model $\Pc$ contains the laws $P$ that factorize according to $\gG$, with fixed treatment alphabets and arbitrary standard Borel state spaces for the other variables, including hidden ones. For every valid $\bZ$ and every $\ba\in\mathcal A$, we require $P(\bA=\ba\mid\bZ)>0$ almost surely and assume all means and variances below are finite. Faithfulness is not assumed.

For each valid adjustment set $\bZ$, let $e_{\bZ,\ba}=P(\bA=\ba\mid\bZ)$, $m_{\bZ,\ba}=\E_P[Y\mid \bA=\ba,\bZ]$ and $\sigma^2_{\bZ,\ba}=\Var_P(Y\mid \bA=\ba,\bZ)$. Since $\bZ$ is valid, the interventional mean is $\mu_{\ba}(P)=\E_P[Y(\ba)]=\E_P[m_{\bZ,\ba}]$. In the nonparametric model for $(\bZ,\bA,Y)$, a regular asymptotically linear estimator of $\E_P[m_{\bZ,\ba}]$ has the influence function
\begin{equation}
\phi_{\bZ,\ba}=\frac{\ind\{\bA=\ba\}}{e_{\bZ,\ba}}(Y-m_{\bZ,\ba})
+m_{\bZ,\ba}-\mu_{\ba}(P).
\label{eq:if}
\end{equation}
Its variance is the asymptotic variance of the estimator under $\sqrt n$ scaling \citep{rs2020,ssr2022}.\footnote{%
  \citet{rs2020} use $\sigma^2_{\ba,\bZ}(P)$ for $V_{\bZ}(P,\ba)$.
  We reserve $\sigma^2_{\bZ,\ba}$ for the conditional outcome variance.}
\begin{equation}
V_{\bZ}(P,\ba)=\E_P\!\left[\frac{\sigma_{\bZ,\ba}^2}{e_{\bZ,\ba}}\right]
+\Var_P(m_{\bZ,\ba}).
\label{eq:variance}
\end{equation}

For a fixed nonzero weight vector $\lambda=(\lambda_{\ba})_{\ba\in\mathcal A}$, define the contrast $\theta_\lambda(P)=\sum_{\ba}\lambda_{\ba}\mu_{\ba}(P)$. It has influence function $\phi_{\bZ}^\lambda=\sum_{\ba}\lambda_{\ba}\phi_{\bZ,\ba}$, and its variance is $V_{\bZ}^\lambda(P)=\E_P\bigl[\sum_{\ba}\lambda_{\ba}^2\sigma_{\bZ,\ba}^2/e_{\bZ,\ba}\bigr]+\Var_P\bigl(\sum_{\ba}\lambda_{\ba}m_{\bZ,\ba}\bigr)$. For a single binary treatment with $\mathcal A=\{0,1\}$, the weights $\lambda=(-1,1)$ give the average treatment effect.

We extend the uniform variance comparison of \citet{ssr2022} for a single treatment to joint interventions and follow \citet{rs2020} for a fixed contrast.

\begin{definition}[Uniformly optimal adjustment sets]
For the collection $\Zc$ of all valid adjustment sets, define
\begin{align}
\Uc_{\rm NP}&=\bigcap_{P\in\Pc}\ \bigcap_{\ba\in\mathcal A}\argmin_{\bZ\in\Zc}V_{\bZ}(P,\ba),\nonumber\\
\Uc_\lambda&=\bigcap_{P\in\Pc}\argmin_{\bZ\in\Zc}V_{\bZ}^\lambda(P).\label{eq:uniform}
\end{align}
\end{definition}

When $\Uc_{\rm NP}\ne\varnothing$, a set in $\Uc_{\rm NP}$ minimizes $V_{\bZ}$ over the same valid competitors for every $P\in\Pc$ and every $\ba\in\mathcal A$. If the minimizer changes with the distribution, so that no set is a minimizer at every $P\in\Pc$, then $\Uc_{\rm NP}=\varnothing$.

\begin{remark*}
Two comparisons hold at every $P\in\Pc$ and can be read off the graph \citep[Lemmas~4--5 in \citealp{rs2020} and Lemmas~1--2 in][]{ssr2022}, and the proofs in \cref{sec:characterization} build on them. Let $\bZ$ be valid, let $\bD'$ be a set of observed vertices outside both $\bZ$ and the forbidden set, and let $\bR'\subseteq\bZ$. Then, at every $P\in\Pc$ and $\ba\in\mathcal A$,
\begin{align*}
(\bA\Perp \bD'\mid\bZ)_{\gG}\ &\Longrightarrow\ V_{\bZ\cup\bD'}\le V_{\bZ},\\
(Y\Perp \bR'\mid \bA,\bZ\setminus\bR')_{\gG}\ &\Longrightarrow\ V_{\bZ\setminus\bR'}\le V_{\bZ},
\end{align*}
and the sets $\bZ\cup\bD'$ and $\bZ\setminus\bR'$ are valid. The first comparison says that adding vertices separated from the treatments never increases the variance. The second says that deleting vertices separated from the outcome never increases it. The same comparisons hold for $V^\lambda$ (\cref{lem:comparisons}).
\end{remark*}

\section{Graphical Characterization of Uniformly Optimal Sets}
\label{sec:characterization}

With hidden variables, a uniformly optimal set may or may not exist. In this section, we demonstrate that two graphical conditions characterize the existence and that both concern the generalized Runge set $\Or$ for joint interventions (\cref{thm:common}).
\begin{equation}
\Uc_{\rm NP}\ne\varnothing\iff\Or\in\Uc_{\rm NP}\iff\text{Conditions I and II}.
\label{eq:overview}
\end{equation}
We first generalize the constructions of Runge and SSR and clarify the relation between the two resulting sets (\cref{sec:constructions}). \Cref{sec:candidate} proves the first equivalence in \cref{eq:overview}, and \cref{sec:existence} proves the second.

\subsection{\texorpdfstring{Extending the Runge and SSR Constructions to Joint Interventions}{Extending the Runge and SSR Constructions to Joint Interventions}}%
\label{sec:constructions}

We generalize the constructions of Runge and SSR, defined in the latent projection $\gD$ and in the full DAG $\gG$ respectively, to multiple treatments. Note that a set of observed vertices is valid in $\gG$ if and only if it passes the projected adjustment criterion in $\gD$ (\cref{lem:projection}). From here on, Runge's set $\Or$ and SSR's set $\Os$ denote the generalized sets.

\paragraph{Generalizing Runge's collider-path construction.}%
Runge's set $\Or$ has three parts,
\begin{equation}
\Or=\bigl(\Pa(\bW)_{\gD}\setminus\bF\bigr)\cup\bC\cup\Pa(\bC)_{\gD},
\label{eq:runge}
\end{equation}
where $\bW=\bN\cap\bW_{\gG}$ is the set of \emph{observed} vertices after the first vertex on proper directed paths. The first term is intuitive, since the parents of $\bW$ explain the outcome directly, and it is the classical O-set when all vertices are observed \citep{henckel2022,rs2020}. The other two parts, $\bC$ and $\Pa(\bC)_{\gD}$, are added because hidden common causes can connect $\bW$ to other observed vertices, which then also carry information about the outcome. Specifically, $\bC$ is defined through bidirected paths of the form $W\leftrightarrow C_1\leftrightarrow\cdots\leftrightarrow C_k$ for $W\in\bW$ and $k\ge1$ \citep[Def.~3]{runge2021}. Each edge represents a hidden common cause of its endpoints. The vertices between $W$ and $C_i$ are colliders, so conditioning on them connects $C_i$ to $W$, and conditioning on $C_i$ connects its parents to $W$. Among the colliders on such paths, $\bC$ collects the \emph{valid colliders}, the nonstarting vertices of the paths on which each nonstarting vertex $C$ lies outside $\bF$ and satisfies
\begin{equation}
C\in\bL\quad\text{or, when } C\notin\bL,\quad (\bA\Perp C\mid\bL)_{\gD}.
\label{eq:eligible-collider}
\end{equation}
Here $\bK=\An(\bA,Y)_{\gD}$ and $\bL=\bK\setminus\bF$ are the observed ancestral vertices and the valid ancestors, respectively. With a single treatment, every directed path from the treatment to $Y$ is proper, and \cref{eq:runge} is the construction of \citet[Defs.~3--4]{runge2021}.

\paragraph{Generalizing SSR's augmented-graph construction.}%
SSR's set $\Os$ is built in the proper back-door graph of $\gD$ restricted to $\bK$. Join two vertices of this graph by an undirected edge whenever a collider path connects them. In the resulting \emph{augmented graph}, $\Os$ consists of the vertices adjacent to $\bW$ that are not in $\bW$ (\cref{app:construction}). With a single treatment and a policy with no covariates, $\Os$ is the set of \citet[Sec.~6]{ssr2022}. Because the augmented graph has only vertices of $\bK$, $\Os$ contains only observed ancestors of $\bA$ and $Y$, whereas $\Or$ can include nonancestors. For example, $\Or$ contains the nonancestors ${\exampleC}$ in \cref{fig:matched-differ} and $V_4$ in \cref{fig:matched-joint}, and $\Os$ omits ${\exampleC}$ and $V_4$. \Cref{thm:construction} shows that $\Os$ equals Runge's construction in \cref{eq:runge} computed in the induced graph $\gD[\bK]$.

\begin{restatable}[Relation between the constructions]{theorem}{RestateConstruction}
\label{thm:construction}
\begin{itemize}
\item[(i)] Both $\Os$ and $\Or$ are valid, and
\begin{equation*}
\Os=\Or(\gD[\bK])\subseteq\Or,
\end{equation*}
with equality if and only if every vertex of $\Or$ is ancestral, or equivalently, every vertex of $\bC$ is ancestral.
\item[(ii)] Among valid sets contained in $\bK$, $\Os$ is uniformly optimal for both variance criteria in \cref{eq:uniform}.
\end{itemize}
\end{restatable}

The final assertion is restricted to ancestral competitors, which explains how SSR's set can be optimal among them for every joint intervention and for every contrast, yet fail globally (\cref{thm:common}).

\subsection{Reduction to Runge's Set}
\label{sec:candidate}

With all valid sets as competitors, it suffices to test $\Or$ for uniform optimality.

\begin{restatable}[Reduction to Runge's set]{theorem}{RestateCompleteness}
\label{thm:completeness}
Under the model in \cref{sec:setting},
\begin{equation}
\Uc_{\rm NP}\ne\varnothing
\quad\Longleftrightarrow\quad
\Or\in\Uc_{\rm NP}.
\label{eq:np-completeness}
\end{equation}
For each fixed $\lambda\ne0$, separately,
\begin{equation}
\Uc_\lambda\ne\varnothing
\quad\Longleftrightarrow\quad
\Or\in\Uc_\lambda.
\label{eq:contrast-completeness}
\end{equation}
Every uniformly optimal set $\bZ$ under either criterion contains $\Or$ and satisfies $(\bA\Perp (\bZ\setminus\Or)\mid\Or)_{\gG}$. Every valid set with these two properties has the same influence function as $\Or$.
\end{restatable}

\paragraph{Proof sketch.}
The direction $\Leftarrow$ of \cref{eq:np-completeness,eq:contrast-completeness} is trivial. For $\Rightarrow$ in \cref{eq:np-completeness}, let $\bZ$ be a valid adjustment set. Then $\bZ$ falls in one of three cases below, and in the first two we can construct a distribution $P\in\Pc$ at which the valid set $\Or$ has strictly smaller variance than $\bZ$.
\begin{enumerate}
\item[\emph{(i)}] $\Or\nsubseteq\bZ$. Since $\bZ$ omits a member of $\Or$, there is a positive finite distribution $P$ that makes the omitted outcome information useful, thus $V_{\Or}(P,\ba)<V_{\bZ}(P,\ba)$ for every $\ba$ (\cref{lem:missing}).
\item[\emph{(ii)}] $\Or\subseteq\bZ$ and $(\bA\notperp (\bZ\setminus\Or)\mid\Or)_{\gG}$. In this case, there is a $P$ at which no covariate predicts the outcome and the propensity $e_{\bZ,\ba}$ varies with $\bZ\setminus\Or$ given $\Or$, so $V_{\Or}(P,\ba)<V_{\bZ}(P,\ba)$ for some $\ba$ (\cref{lem:propensity}).
\item[\emph{(iii)}] $\Or\subseteq\bZ$ and $(\bA\Perp (\bZ\setminus\Or)\mid\Or)_{\gG}$. By \cref{lem:equivalent-supersets}, every set in this case also satisfies $(Y\Perp (\bZ\setminus\Or)\mid \bA,\Or)_{\gG}$. Then $e_{\bZ,\ba}=e_{\Or,\ba}$ and $m_{\bZ,\ba}=m_{\Or,\ba}$ for every $\ba$, so the influence functions are equal, $\phi_{\bZ,\ba}=\phi_{\Or,\ba}$, and so are the variances, $V_{\bZ}(P,\ba)=V_{\Or}(P,\ba)$ at every $P$.
\end{enumerate}
These arguments exclude all other candidates without presuming that $\Or$ is optimal. \Cref{app:completeness} gives the full proof for $V_{\bZ}$ and $V_{\bZ}^\lambda$.

Case (iii) defines the collection
\begin{equation}
\Ec=\{\bZ\in\Zc\mid\Or\subseteq \bZ,\ (\bA\Perp (\bZ\setminus\Or)\mid\Or)_{\gG}\}.
\label{eq:equivalent}
\end{equation}
Its members all have the variance of $\Or$ at every $P$, so they are uniformly optimal together or not at all. Hence $\Uc_{\rm NP}$ is either $\varnothing$ or $\Ec$. In particular, a single distribution at which $\Or$ is outperformed rules out a uniformly optimal set.

\begin{restatable}[Outperforming $\Or$ once rules out a uniformly optimal set]{corollary}{RestateDefeat}
\label{cor:defeat}
If some $P\in\Pc$, $\ba\in\mathcal A$ and valid $\bZ$ satisfy $V_{\bZ}(P,\ba)<V_{\Or}(P,\ba)$, then $\Uc_{\rm NP}=\varnothing$. For each fixed $\lambda\ne0$, a valid set that outperforms $\Or$ under $V^\lambda$ at one distribution similarly implies $\Uc_\lambda=\varnothing$.
\end{restatable}

We now characterize graphically when $\Or$ is uniformly optimal.%

\subsection{Conditions for Uniform Optimality}
\label{sec:existence}

Suppose that $\Or$ is outperformed at some distribution. By \cref{eq:variance}, the better set then has an advantage in explaining the outcome or in the propensity. Condition I excludes the first advantage and Condition II the second (\cref{thm:common}).

For Condition I, we introduce Runge's N-nodes \citep[Thm.~3]{runge2021}, written $\bN_0$ to distinguish them from the observed set $\bN$:
\[
\bN_0=\Sp(\bW\cup \bC)_{\gD}\setminus(\bF\cup\Or),
\]
where $\Sp(\bS)_{\gD}$ is the set of vertices joined to a vertex of $\bS$ by a bidirected edge of $\gD$. Thus the N-nodes are adjacent by a bidirected edge to the outcome, a mediator, or a valid collider, but Runge's construction excludes them as they fail \cref{eq:eligible-collider}. In other words, an N-node can explain the outcome but is not separated from the treatment given $\bL$, so $\Or$ cannot include it. We use the following versions of Runge's conditions.

\paragraph{Condition I.}
For every bidirected path
\[
N\leftrightarrow C_1\leftrightarrow\cdots\leftrightarrow C_k\leftrightarrow W,
\]
where $N\in\bN_0$, $C_i\in\bC$, and $W\in\bW$, no valid adjustment set contains $\{N,C_1,\ldots,C_k\}$. The case $k=0$ is allowed.

\paragraph{Condition II.}
Condition II requires separation of the treatment and the variables added to $\Os$ in forming $\Or$.
\begin{equation}
(\bA\Perp (\Or\setminus\Os)\mid\Os)_{\gG}.
\label{eq:ii}
\end{equation}
We prove that, for a single treatment, \cref{eq:ii} is equivalent to Runge's original Condition II, which is stated using treatment-dependent vertices and extended collider paths (\cref{lem:ii-singleton}). By \cref{eq:ii}, adding these vertices leaves the propensity of every $\ba\in\mathcal A$ unchanged given $\Os$, so $\Or$ is never worse than $\Os$ at any distribution (remark in \cref{sec:setting}).

The next theorem shows that the two conditions decide the existence of a uniformly optimal set.

\begin{restatable}[Graphical characterization of uniformly optimal sets]{theorem}{RestateCharacterization}
\label{thm:common}
Under the model in \cref{sec:setting}, for every fixed $\lambda\ne0$,
\begin{equation}
\Uc_{\rm NP}=\Uc_\lambda=
\begin{cases}
\Ec,&\text{if Conditions I and II hold},\\
\varnothing,&\text{otherwise}.
\end{cases}
\label{eq:main}
\end{equation}
The set $\Os$ is uniformly optimal if and only if Conditions I and II hold and $\Os=\Or$.
\end{restatable}

\paragraph{Proof sketch.}
\emph{Sufficiency.} Assume Conditions I and II. By the remark in \cref{sec:setting}, three steps can turn any valid $\bZ$ into $\Or$ without increasing the variance at any distribution. First, add the vertices of $\Or$ separated from the treatment given $\bZ$, and let $\bB_{\bZ}$ be the vertices of $\Or$ in the resulting set. Second, delete the vertices outside $\Or$, since Condition I separates $Y$ from $\bZ\setminus\Or$ given $\bA$ and $\bB_{\bZ}$ (\cref{eq:middle-deletion-ci}). Third, add the remaining vertices of $\Or$, which Condition II separates from $\bA$ given $\bB_{\bZ}$. Hence $V_{\bZ}(P,\ba)\ge V_{\Or}(P,\ba)$ for every valid $\bZ$, every $P$ and every $\ba$ (\cref{app:common}).

\emph{Necessity.} If Condition I fails, we can construct a $P\in\Pc$ at which a valid set that contains an N-node has strictly smaller variance than $\Or$ (\cref{lem:missing}); if Condition II fails, we can construct one at which $\Os$ does (\cref{lem:propensity}). In both cases $\Or\notin\Uc_{\rm NP}$, and \cref{thm:completeness} gives $\Uc_{\rm NP}=\varnothing$. \Cref{app:comparison,app:common} give the full proof for $V_{\bZ}$ and $V_{\bZ}^\lambda$, without Runge's information criterion.

Thus satisfaction of Conditions I and II, uniform optimality of $\Or$, and existence of a uniformly optimal set are equivalent, and $\Ec$ in \cref{eq:equivalent} lists all such sets. \Cref{fig:relations} summarizes the result for graphs with hidden variables. The uniformly optimal sets are the same for the interventional means and for every fixed contrast $\theta_\lambda$, including any difference between two joint intervention means. Runge's adjustment information extends to joint interventions and selects the same uniformly optimal sets as the asymptotic variance (\cref{sec:pointwise}).

\begin{figure}[t]
\centering
\begingroup
\figurefont
\begin{tikzpicture}[x=1cm,y=1cm,font=\small]
\draw[rounded corners=3pt] (-.10,0) rectangle (8.10,3.15);
\node[font=\small] at (4.0,2.88) {Graphs admitting adjustment with hidden variables};
\draw[fill=optpale,draw=optblue,rounded corners=3pt] (.18,.20) rectangle (4.76,2.50);
\node[align=center,font=\small] at (2.47,2.13) {Uniformly optimal set exists};
\node[align=center,font=\small] at (2.47,1.71) {$\Or$ is uniformly optimal};
\draw[fill=ssrpale,draw=ssrgreen,rounded corners=3pt] (.48,.42) rectangle (4.46,1.33);
\node[align=center,font=\small] at (2.47,.87) {$\Os$ is uniformly optimal\\$\Os=\Or$};
\draw[fill=failpale,draw=failred,rounded corners=3pt] (4.97,.20) rectangle (7.82,2.50);
\node[align=center,text=failred,font=\small] at (6.40,1.96) {No uniformly\\optimal set};
\node[align=center,font=\small] at (6.40,.98) {$\Or$ remains valid;\\the optimal set can\\depend on $P$};
\end{tikzpicture}
\endgroup
\caption{Which graphs with hidden variables have a uniformly optimal set. The two outer colored regions are disjoint and cover all graphs of \cref{sec:setting} (\cref{thm:common}). Inside the left one, $\Os$ is uniformly optimal exactly when $\Os=\Or$.
}
\label{fig:relations}
\end{figure}
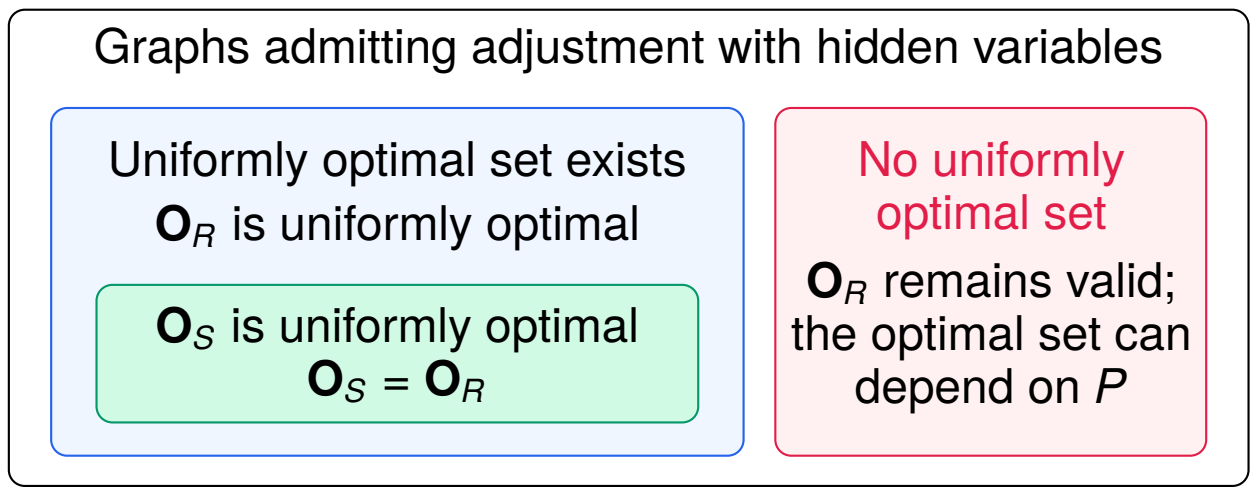

\begin{figure}[t]
\centering
\begingroup
\figurefont
\tikzset{
  np node/.append style={minimum size=5.2mm,inner sep=.8pt,font=\fontsize{8}{9}\selectfont},
  picked/.style={np node,draw=optblue,fill=optpale}
}
\begin{tikzpicture}[x=1cm,y=.8cm]
\node[np node] (X) at (0,1.65) {$V_3$};
\node[picked] (C) at (1,1.70) {$V_2$};
\node[np hidden] (U1) at (2,1.98) {$U_1$};
\node[np node,draw=failred] (N) at (3,1.70) {$V_5$};
\node[np node] (A1) at (4,1.98) {$A_1$};
\node[picked] (P) at (3,.8) {$V_1$};
\node[np node] (A2) at (.32,0) {$A_2$};
\node[np node] (M) at (2,0) {$V_4$};
\node[np hidden] (U2) at ($(C.center)!.5!(M.center)$) {$U_2$};
\node[np node] (Y) at (4,0) {$Y$};
\draw[np directed] (A2)--(M);
\draw[np directed] (M)--(Y);
\draw[np directed] (P)--(M);
\draw[np directed] (A1)--(Y);
\draw[np directed] (A1)--(N);
\draw[np directed] (U1)--(N);
\draw[np directed] (U1)--(C);
\draw[np directed] (U2)--(C);
\draw[np directed] (U2)--(M);
\draw[np directed] (C)--(X);
\end{tikzpicture}\par\smallskip
{\small $\Os=\{V_1\},\quad\Or=\{V_1,V_2\},\quad\Ec=\bigl\{\{V_1,V_2\},\{V_1,V_2,V_3\}\bigr\}$\par}
\endgroup
\caption{One graph for the construction and optimality results, with treatments $A_1,A_2$, outcome $Y$ and hidden $U_1,U_2$ (dashed circles). Blue vertices form $\Or$, and the red vertex $V_5$ is an N-node. A valid set may contain $V_2$ or $V_5$ but not both, since conditioning on both connects $A_1$ to $Y$ through $U_1$, $U_2$ and $V_4$.}
\label{fig:worked}
\end{figure}

\begin{example}[Every uniformly optimal set]
In the graph of \cref{fig:worked}, $\bW=\{V_4,Y\}$, $\Or=\{V_1,V_2\}$ and $\Os=\{V_1\}$. The collider $V_2$ is separated from $\bA$ given $V_1$, giving Condition II. Here $\bN_0=\{V_5\}$, and the only path of Condition I, $V_5\leftrightarrow V_2\leftrightarrow V_4$, requires $V_5$ and $V_2$ together. Conditioning on both opens the non-causal path $A_1\to V_5\leftrightarrow V_2\leftrightarrow V_4\to Y$, so no valid set contains both. Both conditions hold. The only permissible treatment-separated addition to $\Or$ is $V_3$, a child of $V_2$. Hence the uniformly optimal sets are exactly $\{V_1,V_2\}$ and $\{V_1,V_2,V_3\}$.
\end{example}

\section{\texorpdfstring{Algorithms for Testing Existence and Constructing a Uniformly Optimal Set}{Algorithms for Testing Existence and Constructing a Uniformly Optimal Set}}
\label{sec:algorithms}

In this section, we develop an algorithm to decide whether a uniformly optimal adjustment set exists. The main difficulty is to test Condition I without checking its bidirected paths one by one. While Condition II is a single separation test, for Condition I we must decide whether the vertices on a bidirected path from an N-node to $\bW$ can lie together in a valid adjustment set. The number of such paths can grow exponentially.

\begin{restatable}[coNP-completeness of Condition I]{theorem}{RestateComplexity}
\label{thm:complexity}
For a full DAG with designated observed treatments $\bA$ and outcome $Y$, suppose a proper directed path and a valid adjustment set exist. Deciding whether Condition I fails is {NP-complete. Equivalently, deciding} whether it holds is coNP-complete. Both claims hold for any fixed positive number of treatments.
\end{restatable}

\Cref{thm:common} shows that a uniformly optimal adjustment set exists exactly when both Conditions I and II hold. Deciding whether such a set exists is coNP-complete even on graphs that satisfy Condition II.
With a bounded number of hidden vertices, the algorithm below decides existence in polynomial time.%
\footnote{Whether $\Os$ is uniformly optimal is always decidable in polynomial time (\cref{app:ssr-test}).}

\begin{figure*}[t]
\centering
\begingroup
\figurefont
\tikzset{
  np node/.append style={minimum size=4.9mm,inner sep=.5pt,font=\fontsize{7.4}{8.4}\selectfont},
  picked/.style={np node,draw=optblue,fill=optpale},
  nnode/.style={np node,draw=failred},
  hebase/.style={line width=.85pt},
  hen/.style={line width=.85pt,draw=failred},
  hec/.style={line width=.85pt,draw=optblue},
  heshade/.style={line width=6.9mm,line cap=round,line join=round},
  helab/.style={font=\scriptsize,inner sep=1.5pt}
}
\newcommand{\algNodes}[2]{%
\node[np node] (A1) at (0,1.6) {$A_1$};
\node[np node] (A2) at (0,.4) {$A_2$};
\node[#2] (V1) at (.72,2.4) {$V_1$};
\node[#1] (V2) at (2.2,1.95) {$V_2$};
\node[np node] (V3) at (1.45,1) {$V_3$};
\node[np node] (Y) at (2.9,1) {$Y$};
\node[#2] (V4) at (.72,-.4) {$V_4$};
\node[#1] (V5) at (2.2,-.4) {$V_5$};
\draw[np directed] (A1)--(V3);
\draw[np directed] (A2)--(V3);
\draw[np directed] (V3)--(Y);
\draw[np directed] (V2)--(V3);
\draw[np directed] (A1)--(V1);
\draw[np directed] (A2)--(V4);
}
\begin{minipage}[t]{.24\textwidth}
\centering
\begin{tikzpicture}[x=1cm,y=1cm]
\path[use as bounding box] (-.35,-.75) rectangle (3.25,2.75);
\algNodes{np node}{np node}
\coordinate (U3mid) at ($(V1.center)!.5!(V3.center)$);
\node[np hidden] (U3) at ($(U3mid)!5mm!90:(V3.center)$) {$U_3$};
\node[np hidden] (U1) at (1.45,-.22) {$U_1$};
\node[np hidden] (U2) at (2.93,.11) {$U_2$};
\draw[np directed] (U3)--(V1);
\draw[np directed] (U3)--(V3);
\draw[np directed] (U1)--(V4);
\draw[np directed] (U1)--(V5);
\draw[np directed] (U2)--(V5);
\draw[np directed] (U2)--(Y);
\end{tikzpicture}\par
\npPanel{a}{Full DAG $\gG$}
\end{minipage}\hfill
\begin{minipage}[t]{.24\textwidth}
\centering
\begin{tikzpicture}[x=1cm,y=1cm]
\path[use as bounding box] (-.35,-.75) rectangle (3.25,2.75);
\algNodes{picked}{nnode}
\draw[np bidirected] (V1)--(V3);
\draw[np bidirected] (V4)--(V5);
\draw[np bidirected] (V5)--(Y);
\end{tikzpicture}\par
\npPanel{b}{Latent projection $\gD$}
\end{minipage}\hfill
\begin{minipage}[t]{.24\textwidth}
\centering
\begin{tikzpicture}[x=1cm,y=1cm]
\path[use as bounding box] (-.35,-.75) rectangle (3.25,2.75);
\begin{scope}[yshift=-2.8mm]
\node[font=\scriptsize,anchor=south] at (0,2.32) {side $0$};
\node[font=\scriptsize,anchor=south] at (1.3,2.32) {either};
\node[font=\scriptsize,anchor=south] at (2.7,2.32) {side $1$};
\node[np node] (A1) at (0,1.9) {$A_1$};
\node[np node] (A2) at (0,.3) {$A_2$};
\node[np hidden] (U1) at (1.3,.3) {$U_1$};
\node[np hidden] (U3) at (2.45,1.9) {$U_3$};
\node[np node] (Y) at (2.95,1.1) {$Y$};
\node[np hidden] (U2) at (2.45,.3) {$U_2$};
\begin{scope}[on background layer]
\draw[heshade,optpale] (A1.center)--(A2.center);
\draw[heshade,black!7] (1.3,1.9)--(U1.center);
\filldraw[heshade,ssrpale] (U3.center)--(Y.center)--(U2.center)--cycle;
\end{scope}
\draw[hebase] (U3)--(Y);
\draw[hebase] (Y)--node[helab,right]{$\bE_0$}(U2);
\draw[hebase] (U3)--(U2);
\draw[hen] (A1)--node[helab,above]{$\bE_{V_1}$}(U3);
\draw[hen] (A2)--node[helab,above]{$\bE_{V_4}$}(U1);
\draw[hec] (U1)--node[helab,above]{$\bE_{V_5}$}(U2);
\end{scope}
\end{tikzpicture}\par
\npPanel{c}{Terminal graph}
\end{minipage}\hfill
\begin{minipage}[t]{.24\textwidth}
\centering
\begin{tikzpicture}[x=1cm,y=1cm]
\path[use as bounding box] (-.35,-.75) rectangle (3.25,2.75);
\node[font=\scriptsize,inner sep=0pt] (cuts) at (1.45,1.55) {%
  \setlength{\tabcolsep}{2.5pt}%
  \begin{tabular}{@{}lcc@{}}
    \toprule
    $U_1$ on & Crossing & $\bZ_\tau$\\
    \midrule
    side $0$ & $\bE_{V_1},\bE_{V_5}$ & $\{V_2,V_4\}$\\
    side $1$ & $\bE_{V_1},\bE_{V_4}$ & \textcolor{optblue}{$\{V_2,V_5\}$}\\
    \bottomrule
  \end{tabular}};
\node[font=\scriptsize,align=center,anchor=north,inner sep=0pt]
  at ([yshift=-3pt]cuts.south) {Paths of Condition I\\$V_1\leftrightarrow V_3$,\ \ $V_4\leftrightarrow V_5\leftrightarrow Y$\\{No cut admits all required}\\{vertices of either path}};
\end{tikzpicture}\par
\npPanel{d}{Two hidden cuts}
\end{minipage}
\endgroup
\caption{The hidden-cut algorithm for treatments $\bA=\{A_1,A_2\}$, outcome $Y$ and hidden $U_1,U_2,U_3$.
(a) Deleting $A_1\to V_3$ and $A_2\to V_3$ from $\gG$ gives the proper back-door graph $\gH$.
(b) In the latent projection of $\gG$, $\bW=\{V_3,Y\}$, $\bC=\{V_5\}$ and $\bN_0=\{V_1,V_4\}$ (red), and Condition II holds for $\Or$ (blue) and $\Os=\{V_2\}$.
(c) Black edges form $\bE_0$, and each set $\bE_Q$ has the color of $Q$ in (b). $\bE_0$ ties $U_2$ and $U_3$ to $Y$, so only $U_1$ can lie on either side.
(d) $V_1$ lies in no $\bZ_\tau$ and $V_4,V_5$ never lie together, so Condition I holds and the algorithm returns $\Or$.}
\label{fig:hidden-example}
\end{figure*}

\begin{samepage}
\subsection{The Hidden-Cut Algorithm}
\label{sec:hidden-cut}

We devise a hidden-cut algorithm that returns the smallest uniformly optimal adjustment set if one exists (\cref{alg:hidden-cut}). {It begins with two polynomial-time checks. The first one tests whether the set $\bL$ of \cref{sec:constructions} is valid, which holds exactly when the graph admits a valid adjustment set (\cref{lem:completion} and lines~\ref{line:build}--\ref{line:novalid-return}). The second one constructs $\Or$ and $\Os$ and checks Condition II (lines~\ref{line:compute}--\ref{line:iifail}).}
If both checks pass, we reduce the graph, build the terminal-graph edges, and {go through the hidden cuts to check whether Condition I is violated} (lines~\ref{line:reduce}--\ref{line:ifail}).
\par\end{samepage}

{Hidden cuts are defined as divisions of the graph into two sides (line~\ref{line:cuts}). Each hidden cut $\tau$ puts all treatments on one side and the outcome on the other, and places the hidden vertices according to certain rules. We then derive a valid set $\bZ_\tau$ from each cut and use the fact that every valid adjustment set is contained in one of these sets (\cref{lem:terminal-cuts}). Finally, Condition I fails exactly when some $\bZ_\tau$ contains an N-node and all the internal colliders on one of the bidirected paths in the condition (lines~\ref{line:loop}--\ref{line:ifail}). If no $\bZ_\tau$ does, the algorithm returns $\Or$ (line~\ref{line:return-optimum}).}

\paragraph{{Reduced graph.}}
Before the cut search, the algorithm replaces $\gG$ with a reduced DAG $\mathcal G_\star$. Starting from each hidden vertex, it follows directed paths and collects the first observed vertices on those paths into a set. It keeps the directed edges of $\gD$ and adds one hidden root pointing to the members of each inclusion-maximal set of size at least two.\footnote{{A collected set is inclusion-maximal if no other collected set properly contains it.}} The reduced DAG preserves the latent projection $\gD$ and leaves $h_\star\le h$ hidden vertices for the cut search{, where $h$ is the number of hidden vertices of $\gG$} (\cref{app:hidden-reduction}).

\begin{algorithm}[t]
\caption{Finding a uniformly optimal set by hidden cuts}%
\label{alg:hidden-cut}
\renewcommand{\algorithmicinput}{\textbf{Input:}}
\renewcommand{\algorithmicoutput}{\textbf{Output:}}
\renewcommand{\algorithmiccomment}[1]{\hfill$\triangleright$~#1}
\begin{algorithmic}[1]
\INPUT DAG $\gG$, observed set $\bN$, treatments $\bA$, outcome $Y$
\OUTPUT Smallest uniformly optimal set or \textsc{None}
\STATE build the joint $\gH$ and compute $\bF_{\gG}$ and $\bL$\linelabel{line:build}%
\IF{$\bL$ is not valid}\linelabel{line:novalid}%
\STATE \textbf{return} \textsc{None} \COMMENT{No valid adjustment set}\linelabel{line:novalid-return}
\ENDIF
\smallskip
\STATE build $\gD$. Compute $\bW$, $\bC$, $\bN_0$ and $\Or$ in $\gD$, and $\Os=\Or(\gD[\bK])$\linelabel{line:compute}
\IF{$(\bA\notperp (\Or\setminus\Os)\mid\Os)_{\gG}$}\linelabel{line:ii}
\STATE \textbf{return} \textsc{None} \COMMENT{Condition II fails}\linelabel{line:iifail}
\ENDIF
\smallskip
\STATE construct $\mathcal G_\star$ and its proper back-door graph\linelabel{line:reduce}
\STATE in $\mathcal G_\star$, build the terminal-graph edges $\bE_0$ and $\bE_Q$ for $Q\in\bC\cup\bN_0$\linelabel{line:edges}%
\STATE cuts $\leftarrow$ hidden cuts with all $\bA$ on side $0$\linelabel{line:cuts}
\FOR{each cut $\tau$ in cuts}\linelabel{line:loop}
\STATE let $\bS$ contain those $Q\in\bC\cup\bN_0$ for which no edge of $\bE_Q$ crosses $\tau$\linelabel{line:sets}
\IF{$\gD$ has a bidirected path from $\bN_0\cap\bS$ to $\bW$ with all internal vertices in $\bC\cap\bS$}\linelabel{line:test}
\STATE \textbf{return} \textsc{None} \COMMENT{Condition I fails}\linelabel{line:ifail}
\ENDIF
\ENDFOR
\smallskip
\STATE \textbf{return} $\Or$ \COMMENT{Both conditions hold}\linelabel{line:return-optimum}
\end{algorithmic}
\end{algorithm}

\paragraph{Moral graph and validity.}
To express adjustment validity as an undirected separation test, we use a moral graph. For a set $\bZ$ of observed vertices outside the forbidden set $\bF_{\gG}$, we construct this graph by restricting $\gH$ to the ancestors of $\bA$, $Y$ and $\bZ$, joining every two vertices that have a common child, and dropping the directions of the edges. By the constructive back-door criterion, $\bZ$ is valid exactly when deleting $\bZ$ leaves no treatment connected to $Y$ in this moral graph \citep{zander2019,lauritzen1990}. In the moral graph, thus, conditioning on a vertex becomes deleting it.

\paragraph{Baseline and labeled edges.}
Once the observed vertices outside $\bF_{\gG}$ are deleted from the moral graph, {whether some valid set contains a given set $\bQ$ of observed vertices} depends only on the connections among the \emph{terminals} $\bT$, which are the treatments, $Y$ and the hidden vertices. We record these connections as two types of edges, \emph{baseline edges} and \emph{labeled edges}. The baseline edges $\bE_0$ join every two terminals that are connected in the moral graph of the subgraph of $\gH$ induced by $\An(\bA,Y)_{\gH}$ once $\bL$ is deleted. In \cref{fig:hidden-example}, $\bL=\{V_2\}$. Once $V_2$ is deleted, $U_3$ still reaches $Y$ through $V_3$ and $U_2$ is a parent of $Y$, so $\bE_0=\{U_2U_3,U_2Y,U_3Y\}$.

For an observed vertex $Q\notin\bF_{\gG}$, the labeled edges $\bE_Q$ join every two terminals that are adjacent in the moral graph of the subgraph of $\gH$ induced by $\An(Q)_{\gH}$. These edges represent the connections among terminals that adding $Q$ to the adjustment set creates (\cref{app:terminal-graph}). In \cref{fig:hidden-example}, $A_1$ and $U_3$ are the two parents of $V_1$, so $\bE_{V_1}=\{A_1U_3\}$. Likewise $\bE_{V_4}=\{A_2U_1\}$ and $\bE_{V_5}=\{U_1U_2\}$.

\paragraph{Terminal graph.}
To test which covariates can appear together in a valid set, we build a terminal graph.
 For a set $\bQ$ of observed vertices outside $\bF_{\gG}$, the \emph{terminal graph} $\mathcal T(\bQ)$ is the graph on $\bT$ with the edges $\bE_0\cup\bigcup_{Q\in\bQ}\bE_Q$.

\begin{restatable}[Condition I on the terminal graph]{proposition}{RestateTerminalGraph}\label{prop:terminal-graph}
Let $\bQ\subseteq\bN\setminus\bF_{\gG}$.
\begin{itemize}
\item[(i)] A valid adjustment set containing $\bQ$ exists if and only if no treatment is connected to $Y$ in $\mathcal T(\bQ)$.
\item[(ii)] Condition I fails if and only if, for some path $N\leftrightarrow C_1\leftrightarrow\cdots\leftrightarrow C_k\leftrightarrow W$ of Condition I with $\{N,C_1,\ldots,C_k\}\subseteq\bN\setminus\bF_{\gG}$, no treatment is connected to $Y$ in $\mathcal T(\{N,C_1,\ldots,C_k\})$.
\end{itemize}
\end{restatable}

In \cref{fig:hidden-example}, the paths of Condition I are $V_1\leftrightarrow V_3$ and $V_4\leftrightarrow V_5\leftrightarrow Y$. In $\mathcal T(V_1)$ the edges $A_1U_3$ and $U_3Y$ connect $A_1$ to $Y$, and in $\mathcal T(\{V_4,V_5\})$ the edges $A_2U_1$, $U_1U_2$ and $U_2Y$ connect $A_2$ to $Y$. Hence no valid set contains $V_1$, and none contains both $V_4$ and $V_5$.
Condition I requires only the N-node and the internal colliders of a single path to occur together in a valid set, so line~\ref{line:edges} of \cref{alg:hidden-cut} builds $\bE_Q$ only for $Q\in\bC\cup\bN_0$, all of which lie outside $\bF$, together with $\bE_0$.

\paragraph{Hidden cuts and Condition I.}
Testing \cref{prop:terminal-graph}(ii) path by path can take exponentially many tests. Hidden cuts test all paths at once.

A hidden cut $\tau$ divides the terminals into two sides, side $0$ with all treatments and side $1$ with $Y$, without splitting a baseline edge. The observed vertices $Q\notin\bF_{\gG}$ whose labeled edges do not cross the cut can all be added to the adjustment set together without connecting any treatment to $Y$ (\cref{prop:terminal-graph}(i)). They form a valid set $\bZ_\tau$, the largest one under this cut, and every valid set is contained in some $\bZ_\tau$ (\cref{lem:terminal-cuts}). Hence Condition I fails exactly when some $\bZ_\tau$ contains an N-node and all the internal colliders on a bidirected path of Condition I (\cref{prop:relevant}).

\begin{example}[A hidden-cut search]
In \cref{fig:hidden-example}, $\bW=\{V_3,Y\}$, $\bC=\{V_5\}$, $\bN_0=\{V_1,V_4\}$, $\Or=\{V_2,V_5\}$ and $\Os=\{V_2\}$, and Condition II holds because $\bA$ is separated from $V_5$ given $V_2$. The baseline edges tie $U_2$ and $U_3$ to $Y$, so the cuts differ only in the side of $U_1$. Every cut removes $V_1$ from $\bZ_\tau$. Placing $U_1$ on the side of $\bA$ removes $V_5$, and placing it on the side of $Y$ removes $V_4$ (\cref{fig:hidden-example}(d)). {No cut admits all required vertices of either path}, so Condition I holds and the algorithm returns $\Or=\{V_2,V_5\}$.
\end{example}

\subsection{Correctness and Running Time}
\label{sec:correctness}

Combining \cref{lem:completion}, \cref{prop:relevant} and \cref{thm:common}, we obtain the following guarantee for \cref{alg:hidden-cut}.

\begin{restatable}[Soundness and completeness]{theorem}{RestateHiddenCut}\label{thm:hidden}
\Cref{alg:hidden-cut} returns the smallest uniformly optimal adjustment set $\Or$ if one exists and \textup{\textsc{None}} otherwise.
\end{restatable}

\paragraph{Running time.}
\Cref{alg:hidden-cut} runs in $O(2^{h_\star}\operatorname{poly}(|\gG|))$ time, since lines~\ref{line:build}--\ref{line:edges} and each cut check are polynomial in $|\gG|$ and there are at most $2^{h_\star}$ cuts. A cut never splits a baseline edge, so it puts each component under $\bE_0$, called a \emph{baseline component}, on one side. The component of $Y$ is fixed to side $1$ and the components containing a treatment to side $0$. The remaining components are free, and a cut is determined by their sides. In $\mathcal G_\star$, each free baseline component contains at least one of the $h_\star$ hidden roots, which bounds the number of cuts by $2^{h_\star}$ rather than the $2^h$ of $\gG$.

The cut search can often be reduced further. Consider the component of $Y$ after adding all labeled edges built in line~\ref{line:edges}. If it contains no treatment, one cut suffices. Otherwise, all terminals outside it can be placed on side $0$ (\cref{prop:components}), and only the $r$ free baseline components inside it need both sides. At most $2^r$ cuts then remain, where $r\le h_\star-1$.

\section{Conclusion}
\label{sec:discussion}

In a causal graph with hidden variables, valid adjustment may be possible, but the variance-minimizing choice can depend on the distribution. Uniform optimality asks for {the set} that minimizes variance at every joint assignment and every distribution in the common model. For a single treatment, \citet{ssr2022} gave sufficient graphical conditions for their ancestor-based set to minimize nonparametric asymptotic variance uniformly{, and} \citet{runge2021} gave necessary and sufficient graphical conditions for the existence of a set that uniformly maximizes adjustment information. {For nonparametric adjustment, the two criteria can favor different sets at the same distribution.}

We characterize when a uniformly optimal nonparametric adjustment set exists for joint interventions in causal DAGs with hidden variables. We extend Runge's two conditions to joint interventions on finite-valued treatments. In the model of \cref{sec:setting}, these conditions are necessary and sufficient for a uniformly variance-optimal adjustment set to exist. The conditions also characterize when one set uniformly maximizes joint adjustment information. The two criteria select exactly the same uniformly optimal sets (\cref{thm:common,cor:information}). When an optimum exists, Runge's collider-path construction yields the smallest set under inclusion. In that case, SSR's ancestor-based set is optimal exactly when the two sets coincide. {Graphical separation characterizes all other optima.} Our sound and complete hidden-cut algorithm decides existence and returns the smallest optimum whenever one exists (\cref{thm:hidden}). Deciding whether a uniformly optimal adjustment set exists is coNP-complete, and the algorithm runs in time polynomial in the graph size and exponential only in the number of hidden roots after reduction.
\section*{Impact Statement}
This work studies the precision of causal estimates under an assumed causal graph. Its guarantees do not establish that a given graph is correct, remove the need for overlap, or justify causal conclusions from observational data without the stated assumptions. In applications, those assumptions and the uncertainty in estimating nuisance functions require separate assessment.

\bibliography{references}

@inproceedings{runge2021,
  author = {Runge, Jakob},
  title = {Necessary and Sufficient Graphical Conditions for Optimal Adjustment Sets in Causal Graphical Models with Hidden Variables},
  booktitle = {Advances in Neural Information Processing Systems},
  volume = {34},
  pages = {15762--15773},
  year = {2021},
  url = {https://arxiv.org/abs/2102.10324v4},
  note = {Proof references use the corrected supplement and arXiv:2102.10324v4 (2023)}
}

@article{ssr2022,
  author = {Smucler, Ezequiel and Sapienza, Facundo and Rotnitzky, Andrea},
  title = {Efficient Adjustment Sets in Causal Graphical Models with Hidden Variables},
  journal = {Biometrika},
  volume = {109},
  number = {1},
  pages = {49--65},
  year = {2022},
  doi = {10.1093/biomet/asab018},
  url = {https://arxiv.org/abs/2004.10521v3},
  note = {Section and result numbers refer to arXiv:2004.10521v3}
}

@article{rs2020,
  author = {Rotnitzky, Andrea and Smucler, Ezequiel},
  title = {Efficient Adjustment Sets for Population Average Causal Treatment Effect Estimation in Graphical Models},
  journal = {Journal of Machine Learning Research},
  volume = {21},
  number = {188},
  pages = {1--86},
  year = {2020},
  url = {https://jmlr.org/papers/v21/19-1026.html}
}

@article{zander2019,
  author = {{van der Zander}, Benito and Li{\'s}kiewicz, Maciej and Textor, Johannes},
  title = {Separators and Adjustment Sets in Causal Graphs: Complete Criteria and an Algorithmic Framework},
  journal = {Artificial Intelligence},
  volume = {270},
  pages = {1--40},
  year = {2019},
  doi = {10.1016/j.artint.2018.12.006},
  url = {https://arxiv.org/abs/1803.00116}
}

@article{henckel2022,
  author = {Henckel, Leonard and Perkovi{\'c}, Emilija and Maathuis, Marloes H.},
  title = {Graphical Criteria for Efficient Total Effect Estimation via Adjustment in Causal Linear Models},
  journal = {Journal of the Royal Statistical Society: Series B},
  volume = {84},
  number = {2},
  pages = {579--599},
  year = {2022},
  doi = {10.1111/rssb.12451}
}

@article{witte2020,
  author = {Witte, Janine and Henckel, Leonard and Maathuis, Marloes H. and Didelez, Vanessa},
  title = {On Efficient Adjustment in Causal Graphs},
  journal = {Journal of Machine Learning Research},
  volume = {21},
  number = {246},
  pages = {1--45},
  year = {2020},
  url = {https://jmlr.org/papers/v21/20-175.html}
}

@article{evans2016,
  author = {Evans, Robin J.},
  title = {Graphs for Margins of {Bayesian} Networks},
  journal = {Scandinavian Journal of Statistics},
  volume = {43},
  number = {3},
  pages = {625--648},
  year = {2016},
  doi = {10.1111/sjos.12194},
  url = {https://arxiv.org/abs/1408.1809}
}

@article{richardson2017,
  author = {Richardson, Thomas S. and Evans, Robin J. and Robins, James M. and Shpitser, Ilya},
  title = {Nested {Markov} Properties for Acyclic Directed Mixed Graphs},
  journal = {The Annals of Statistics},
  volume = {51},
  number = {1},
  pages = {334--361},
  year = {2023},
  doi = {10.1214/22-AOS2253},
  url = {https://arxiv.org/abs/1701.06686v6}
}

@article{perk2018,
  author = {Perkovi{\'c}, Emilija and Textor, Johannes and Kalisch, Markus and Maathuis, Marloes H.},
  title = {Complete Graphical Characterization and Construction of Adjustment Sets in {Markov} Equivalence Classes of Ancestral Graphs},
  journal = {Journal of Machine Learning Research},
  volume = {18},
  number = {220},
  pages = {1--62},
  year = {2018},
  url = {https://jmlr.org/papers/v18/16-319.html}
}

@misc{okubo2026,
  author = {Okubo, Shoki},
  title = {Optimal Covariate Adjustment beyond the Average Treatment Effect: Treated-Population and Overlap-Weighted Estimands},
  year = {2026},
  howpublished = {arXiv:2609.11222},
  url = {https://arxiv.org/abs/2609.11222v2},
  note = {Version 2, September 13, 2026}
}

@inproceedings{meek1995,
  author = {Meek, Christopher},
  title = {Strong Completeness and Faithfulness in {Bayesian} Networks},
  booktitle = {Proceedings of the Eleventh Conference on Uncertainty in Artificial Intelligence},
  pages = {411--418},
  year = {1995},
  url = {https://arxiv.org/abs/1302.4973}
}

@article{kovac2013,
  author = {Kov{\'a}{\v{c}}, Jakub},
  title = {Complexity of the Path Avoiding Forbidden Pairs Problem Revisited},
  journal = {Discrete Applied Mathematics},
  volume = {161},
  number = {10--11},
  pages = {1506--1512},
  year = {2013},
  doi = {10.1016/j.dam.2012.12.022}
}

@incollection{karp1972,
  author = {Karp, Richard M.},
  title = {Reducibility among Combinatorial Problems},
  booktitle = {Complexity of Computer Computations},
  editor = {Miller, Raymond E. and Thatcher, James W. and Bohlinger, Jean D.},
  pages = {85--103},
  publisher = {Plenum Press},
  year = {1972},
  doi = {10.1007/978-1-4684-2001-2_9}
}

@article{lauritzen1990,
  author = {Lauritzen, Steffen L. and Dawid, A. Philip and Larsen, Birgitte N. and Leimer, Hanns-Georg},
  title = {Independence Properties of Directed {M}arkov Fields},
  journal = {Networks},
  volume = {20},
  number = {5},
  pages = {491--505},
  year = {1990},
  doi = {10.1002/net.3230200503}
}

@article{richardson2003,
  author = {Richardson, Thomas S.},
  title = {Markov Properties for Acyclic Directed Mixed Graphs},
  journal = {Scandinavian Journal of Statistics},
  volume = {30},
  number = {1},
  pages = {145--157},
  year = {2003},
  doi = {10.1111/1467-9469.00323}
}
\bibliographystyle{icml2027}

\clearpage
\appendix
\onecolumn
\section*{Overview of the Appendix}
\Cref{fig:results-overview} shows how the main results and graphical conditions are connected. %
\Cref{app:related} discusses related work and \cref{app:prelim} collects notation and shared preliminaries. The variance, information and algorithm proofs cover joint interventions.

\begin{figure}[!ht]
\centering
\begingroup
\figurefont
\begin{tikzpicture}[
  x=\linewidth,
  y=1pt,
  font=\fontsize{8}{9}\selectfont,
  result/.style={
    draw=black!45, fill=white, rounded corners=3pt, line width=.45pt,
    align=center, anchor=north, inner xsep=5pt, inner ysep=5pt
  },
  half/.style={result,text width=.455\linewidth,minimum height=60pt},
  quarter/.style={result,text width=.215\linewidth,inner xsep=4pt,minimum height=58pt},
  connector/.style={draw=black!65,line width=.55pt},
  uses/.style={connector,-{Stealth[length=4pt,width=4pt]}},
  arrow label/.style={font=\scriptsize,inner sep=2pt}
]
\node[half] (constructions) at (.25,0) {
  \textbf{SSR's set $\Os$ and Runge's set $\Or$}\\[2pt]
  $\Os=\Or(\gD[\bK])\subseteq\Or$\\[2pt]
  \Cref{thm:construction}; \cref{app:construction}
};
\node[half] (comparisons) at (.75,0) {
  \textbf{Compare a valid set with $\Or$}\\[2pt]
  Missing an $\Or$ vertex can increase variance.\\
  So can additions connected to $\bA$ given $\Or$.\\
  Separated additions preserve the influence function.\\[2pt]
  Lems.~\labelcref{lem:equivalent-supersets}, \labelcref{lem:missing}, \labelcref{lem:propensity}; \cref{app:completeness}
};

\node[quarter] (condition-i) at (.125,-73) {
  \textbf{Condition I}\\[2pt]
  No valid set contains\\
  $\{N,C_1,\ldots,C_k\}$ on a path\\
  $N\leftrightarrow C_1\leftrightarrow\cdots\leftrightarrow W$\\
  $N\in\bN_0,C_i\in\bC,W\in\bW$.
};
\node[quarter] (condition-ii) at (.375,-73) {
  \textbf{Condition II}\\[2pt]
  $(\bA\Perp(\Or\setminus\Os)\mid\Os)_{\gG}$\\[2pt]
  \Cref{lem:ii}; \cref{app:common}
};
\node[quarter] (reduction) at (.625,-73) {
  \textbf{Reduce to a single set}\\[2pt]
  $\Uc_{\rm NP}\ne\varnothing\ \Longleftrightarrow\ \Or\in\Uc_{\rm NP}$\\[2pt]
  \Cref{thm:completeness}; \cref{app:completeness}
};
\node[quarter] (defeat) at (.875,-73) {
  \textbf{One strict loss}\\[2pt]
  If $\Or$ is beaten at one $P$,\\
  then $\Uc_{\rm NP}=\varnothing$.\\[2pt]
  \Cref{cor:defeat}; \cref{app:completeness}
};

\node[result,text width=.705\linewidth,minimum height=65pt,draw=optblue!80!black,fill=optpale]
  (characterization) at (.625,-147) {
  \textbf{Existence and all uniform optima}\\[2pt]
  \textit{I and II hold.} Adding, deleting and adding variables shows $\Or$ is optimal.\\
  Then $\Uc_{\rm NP}=\Uc_\lambda=\Ec$.\\
  \textit{I fails.} At some $P$, a valid set containing the required path vertices beats $\Or$.\\
  \textit{II fails.} At some $P$, $\Os$ beats $\Or$.\\[2pt]
  \Cref{thm:common}; \cref{app:common}
};

\node[quarter] (hardness) at (.125,-232) {
  \textbf{Complexity of I}\\[2pt]
  Testing Condition I\\
  is coNP-complete.\\[2pt]
  \Cref{thm:complexity}; \cref{app:complexity}
};
\node[quarter] (terminal) at (.375,-232) {
  \textbf{Terminal graph for I}\\[2pt]
  $\bQ$ extends to a valid set\\
  iff $\mathcal T(\bQ)$ separates $\bA,Y$.\\[2pt]
  \Cref{prop:terminal-graph}; \cref{app:terminal-graph}
};
\node[quarter] (algorithm) at (.625,-232) {
  \textbf{Hidden-cut algorithm}\\[2pt]
  Return $\Or$ or \textrm{\textsc{None}}\\
  in $O(2^h\operatorname{poly}(|\gG|))$ time.\\[2pt]
  \Cref{alg:hidden-cut,sec:correctness}\\
  \cref{app:hidden-correctness}
};
\node[quarter] (information) at (.875,-232) {
  \textbf{Information criterion}\\[2pt]
  $\Uc_J=\Uc_{\rm NP}$\\
  for joint interventions\\[2pt]
  \Cref{cor:information}; \cref{app:information}
};

\draw[uses] (condition-ii.north |- constructions.south) -- (condition-ii.north);
\draw[uses] (reduction.north |- comparisons.south) -- (reduction.north);
\draw[uses] (reduction.east) -- (defeat.west);
\draw[uses] (condition-ii.south) -- (condition-ii.south |- characterization.north);
\draw[uses] (reduction.south) -- (reduction.south |- characterization.north);
\coordinate (condition-i-branch) at (condition-i.south |- characterization.west);
\coordinate (condition-i-tests) at ([yshift=9pt]hardness.north);
\draw[connector] (condition-i.south) -- (condition-i-branch);
\draw[uses] (condition-i-branch) -- (characterization.west);
\draw[connector] (condition-i-branch) -- (condition-i-tests);
\draw[uses] (condition-i-tests) -- (hardness.north);
\draw[uses] (condition-i-tests) -| (terminal.north);
\draw[uses] (terminal.east) -- (terminal.east -| algorithm.west);
\draw[uses] (algorithm.north |- characterization.south) --
  node[midway,right,arrow label] {correctness} (algorithm.north);
\draw[uses] (information.north |- characterization.south) --
  node[midway,right,arrow label] {proof arguments} (information.north);
\end{tikzpicture}
\endgroup
\caption{Relationships among the main results.
An arrow shows where a result or argument is used.}
\label{fig:results-overview}
\end{figure}
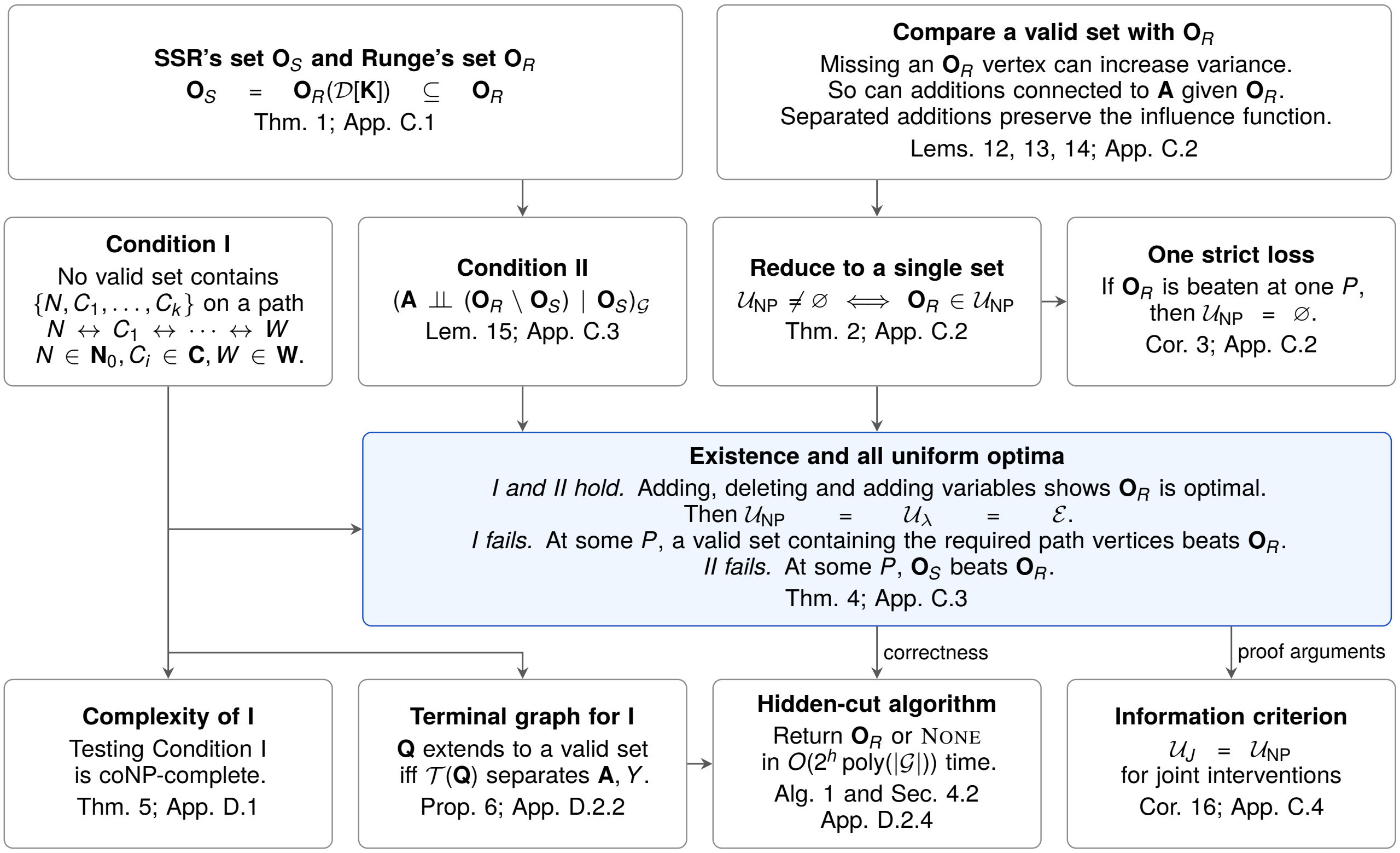

\section{Related Work}
\label[appendix]{app:related}

The search for a uniformly optimal adjustment set starts by separating validity from efficiency. When all variables are observed, \citet[Def.~1 and Thm.~3]{henckel2022} define a valid set called the O-set,
\[
\bO=\Pa(\bW_{\gG})_{\gG}\setminus\bF_{\gG},
\]
the parents of the vertices on proper directed paths after the first treatment, excluding the forbidden set (\cref{sec:setting}), and prove that it has the smallest asymptotic variance among valid sets in linear models. \citet[Thm.~7]{rs2020} establish its nonparametric optimality. {For joint interventions, their theorem uses a time-independent adjustment set, which is one set of covariates for all the treatments.} \citet[Prop.~10]{witte2020} characterize the same set through the forbidden projection.

With hidden variables, as noted in \cref{sec:introduction}, \citet{ssr2022} and \citet{runge2021} construct the two sets recalled in \cref{sec:constructions}. \citet[Thm.~2(1)]{ssr2022} prove that their set has the smallest variance among all valid sets of observed variables when every observed variable is an ancestor of the treatment or the outcome, or no variable is hidden. They also treat policies that depend on observed covariates and compare restricted classes of adjustment sets. Their Example~4 shows that a globally optimal adjustment set for policy evaluation can exist even when neither sufficient condition holds. \citet{runge2021} proves his conditions for {the} adjustment information {$J_{\bZ}=I(\bZ;Y\mid A)-I(A;\bZ)$, where $I$ denotes mutual information}. To transfer them to variance, he assumes correct specification and an asymptotic standard deviation that is strictly increasing in adjustment entropy \citep[Assumption~2]{runge2021}. The least-squares estimator in Gaussian linear models is his example of such an estimator, with a variance that decreases as the adjustment information increases \citep[Sec.~2.2]{runge2021}. Our characterization needs neither the ancestor condition of SSR nor this assumption: Conditions I and II decide uniform optimality for the asymptotic variance of nonparametric adjustment directly. \citet[Thm.~2]{okubo2026} turns to the average effect on the treated and demonstrates that for it the O-set can lose its optimality even when all variables are observed.

\par\pagebreak[2]
\begin{samepage}
\section{Graphical and Statistical Preliminaries}
\label[appendix]{app:prelim}

We introduce graph terminology and then state the lemmas that the later proofs use. All results are proved for the model $\Pc$ of \cref{sec:setting}, whose distributions factorize according to $\gG$.

\par\nobreak\medskip\noindent
\begin{minipage}{\linewidth}
\captionsetup{type=table}
\caption{Notation in \citet{ssr2022}, \citet{runge2021}, and this paper.}
\label{tab:notation-comparison}
\small
\begin{tabular*}{\linewidth}{@{\extracolsep{\fill}}llll@{}}
\toprule
Object & \citet{ssr2022} & \citet{runge2021} & This paper \\
\midrule
Treatment, outcome & $A,Y$ & $X,Y$ & $\bA,Y$ \\
Adjustment set & $\bZ$ & $\bZ$ & $\bZ$ \\
Causal graph & $\gG$ (full DAG) & $\gG$ (observed ADMG) & $\gG$ (full DAG), $\gD$ (latent projection) \\
Observed vertices & $\bN$ & $\bV$ & $\bN$ \\
Mediators and outcome & $\operatorname{cn}(A,Y,\gG)$ & $\bM\cup\{Y\}$ & $\bW_{\gG}$ in $\gG$, $\bW$ in $\gD$ \\
Forbidden set & $\operatorname{forb}(A,Y,\gG)$ & $\mathbf{forb}$ & $\bF_{\gG}$, $\bF_{\gD}$, $\bF$ \\
Valid ancestors (Adjust set) & Admissibility set (unnamed) & $\mathbf{vancs}$ & $\bL$ \\
Valid colliders & --- & $\bC$ & $\bC$ \\
N-nodes & --- & $\bN$ & $\bN_0$ \\
SSR construction & $\bO=\operatorname{nb}_{\mathcal H_1}(Y)$ & --- & $\Os$ \\
Runge construction & --- & $\bO=\bP\cup\bC\cup\mathbf{P}_{\bC}$ & $\Or$ \\
NP asymptotic variance & $\sigma^2_{\pi_a,\bZ}(P)$ & --- & $V_{\bZ}(P,\ba)$ \\
Adjustment information & --- & $J_{\bZ}$ & $J_{\bZ}(P)$ \\
\bottomrule
\end{tabular*}

\smallskip
\footnotesize
\raggedright
\textit{Settings.}
In SSR22 \citep{ssr2022}, we take the policy covariates (their $\bL$) to be empty and use the static intervention $\pi_a$ setting $A$ to $a$. In Runge21 \citep{runge2021}, we take {his pre-defined set $\bS$ of selected conditioning variables to be empty}. The set in SSR's admissibility criterion and Runge's valid ancestors then both equal our $\bL$. Both forbidden sets intersect the observed ancestors of $A,Y$ in $\{A\}\cup\bW$.

\smallskip
\textit{Forbidden sets.}
SSR22 and Runge21 define their forbidden sets in $\gG$ and $\gD$, respectively, in our notation. The inclusion $\bF_{\gD}\subseteq\bN\cap\bF_{\gG}$ can be strict when a mediator is hidden (\cref{lem:projection}). In the notation of \citet[Def.~3]{perk2018}, $\bF_{\gG}=\{A\}\cup\operatorname{Forb}(A,Y,\gG)$.
\end{minipage}
\par
\end{samepage}

\subsection{Graph Terminology}
\label[appendix]{app:notation}

\paragraph{Graphs and edges.}
The definitions in this subsection are stated for a generic graph $\gG=(\bV,\bE)$. Elsewhere $\gG$ is the full DAG. A graph has a finite vertex set $\bV$ and a set $\bE$ of edges between distinct vertices. An edge is \emph{directed}, $X\to X'$, \emph{bidirected}, $X\leftrightarrow X'$, or \emph{undirected}, $X - X'$. In $X\to X'$, $X$ is a \emph{parent} of $X'$ and $X'$ a \emph{child} of $X$; in $X\leftrightarrow X'$, $X$ and $X'$ are \emph{spouses}. Vertices joined by an edge are \emph{adjacent}. For a set $\bS\subseteq\bV$, $\gG[\bS]$ is the subgraph induced by $\bS$.

\paragraph{Paths and colliders.}
A \emph{path} is a sequence of distinct vertices in which consecutive vertices are joined by a specified edge. It is \emph{directed} from its first to its last vertex if every edge points toward the last vertex, and \emph{bidirected} if every edge is bidirected. $X$ is an \emph{ancestor} of $X'$, and $X'$ a \emph{descendant} of $X$, if a directed path leads from $X$ to $X'$. Every vertex is its own ancestor and descendant. A vertex is \emph{ancestral} to a set $\bS$ if it is an ancestor of a vertex of $\bS$, and a set is \emph{ancestral} if it contains the ancestors of its vertices. Without a qualifier, ancestral means ancestral to $\bA\cup\{Y\}$, as in \cref{sec:setting}. An internal vertex of a path is a \emph{collider} on it if both of its edges on the path have an arrowhead at it, as in $\to C\leftarrow$, $\leftrightarrow C\leftarrow$ or $\leftrightarrow C\leftrightarrow$, and a \emph{noncollider} otherwise. A \emph{collider path} is a path whose internal vertices are all colliders. A single edge is a collider path, and so is every bidirected path. {A path from a treatment to $Y$ is \emph{causal} if it is directed toward $Y$ and \emph{non-causal} otherwise, and the vertices of $\bW_{\gG}$ are the \emph{proper causal vertices}.}

\paragraph{DAGs, ADMGs and separation.}
A \emph{directed acyclic graph} (DAG) has only directed edges and no directed cycle. An \emph{acyclic directed mixed graph} (ADMG) has directed and bidirected edges and no directed cycle. A pair of vertices may be joined by both a directed and a bidirected edge. Given a set $\bZ$, a path between vertices outside $\bZ$ is \emph{open} if each of its noncolliders lies outside $\bZ$ and each of its colliders lies in $\An(\bZ)$, and \emph{blocked} otherwise. {A collider that lies in $\An(\bZ)$ is \emph{activated} by $\bZ$, and a directed path from it to a vertex of $\bZ$ is an \emph{activating path}.} For pairwise disjoint vertex sets $\bS$, $\bS'$ and $\bZ$, $\bS$ and $\bS'$ are \emph{separated} given $\bZ$, written $(\bS\Perp \bS'\mid\bZ)_{\gG}$, if every path between them is blocked. This is $d$-separation in a DAG and $m$-separation in an ADMG. In an undirected graph, separation given $\bZ$ means that every path between $\bS$ and $\bS'$ meets $\bZ$.

\paragraph{Latent projection.}
The latent projection $\gD=\operatorname{LP}_{\bN}(\gG)$ is the ADMG on $\bN$ with $X\to X'$ whenever $\gG$ has a directed path from $X$ to $X'$ whose internal vertices are all hidden, and $X\leftrightarrow X'$ whenever $\gG$ has a \emph{fork} between them, two directed paths from a common hidden vertex (its \emph{apex}) to $X$ and $X'$ whose other internal vertices are all hidden. We call such a path an \emph{underlying path} of the edge, and write $\operatorname{LP}_{\bS}$ for the projection onto another set $\bS$. Latent projection preserves ancestor relations and separation among the vertices it keeps \citep[Def.~A.2 and Prop.~1]{richardson2017}.

\paragraph{Moral and augmented graphs.}
In an ADMG, two vertices are adjacent in the undirected \emph{augmented graph} when a collider path joins them. For a DAG, the collider paths are single edges and paths $X\to C\leftarrow X'$, so the augmented graph is the \emph{moral graph}: it joins every two vertices that have a common child and makes all edges undirected. Write $\gG^{\mathrm m}$ for the augmented graph of $\gG$ and $\An(\bA,Y,\bZ)$ for $\An(\bA\cup\{Y\}\cup\bZ)$. The ancestral moral graph of \cref{sec:algorithms} is $\gH^{\mathrm m}_{\bZ}=(\gH[\An(\bA,Y,\bZ)_{\gH}])^{\mathrm m}$. In an undirected graph $\gG$, $\partial_{\gG}\bS$ denotes {the \emph{boundary} of $\bS$,} the vertices outside $\bS$ that are adjacent to $\bS$ \citep[Sec.~2.1.1]{ssr2022}.

\paragraph{The projected adjustment criterion.}
In $\gD$, define $\bW$ and $\gH_{\gD}$ by proper paths as in $\gG$. Write $\bF_{\gD}=\bA\cup\De(\bW)_{\gD}$. We call a set \emph{valid in $\gD$} if it avoids $\bF_{\gD}$ and separates $\bA$ and $Y$ in $\gH_{\gD}$. \Cref{lem:projection} proves that this test agrees with validity in $\gG$.

\paragraph{Sets used in the proofs.}
Recall that $\bK=\An(\bA,Y)_{\gD}$ is the set of observed ancestral vertices. Let $\bM=\bW\setminus\{Y\}$ be the observed mediators and $\bP_0=\Pa(\bW)_{\gD}\setminus\bF$ the parents of $\bW$ outside the forbidden set, so that $\bL=\bK\setminus\bF$ as in \cref{sec:constructions} and $\Or=\bP_0\cup\bC\cup\Pa(\bC)_{\gD}$.

\subsection{Valid Adjustment Sets under Latent Projection}
\label[appendix]{app:validity}

Besides the adjustment criterion and latent projection of \cref{app:notation}, we use that separation in an ADMG can be tested by separation in the augmented graph of the ancestors of the endpoints and the conditioning set, after deleting the conditioning set \citep{richardson2003}. For a DAG this is the ancestral moral graph \citep{lauritzen1990}. We use composition, intersection, and other graphoid properties\footnote{{For example, weak union states that $(\bS\Perp\bS'\cup\bS''\mid\bZ)_{\gG}$ implies $(\bS\Perp\bS'\mid\bZ\cup\bS'')_{\gG}$.}} only for graphical separation, without imposing positivity on arbitrary probability distributions.

\begin{lemma}[Valid adjustment sets of $\gG$ and $\gD$]\label{lem:projection}
A set of observed vertices is a valid adjustment set in $\gG$ if and only if it is one in the latent projection $\gD$. Moreover,
\[
 \bF_{\gD}\subseteq \bN\cap\bF_{\gG},
 \qquad \bZ\text{ valid in }\gD\ \Longrightarrow\ \bZ\cap\bF_{\gG}=\varnothing.
\]
The forbidden-set inclusion can be strict.
\end{lemma}

\begin{proof}
{We first show that no vertex of $\bW_{\gG}$, that is, no proper causal vertex, is an ancestor of a treatment. With a single treatment this is acyclicity. With several treatments it follows from the assumption that a valid set exists (\cref{sec:setting}). Otherwise, follow a directed path from some $W\in\bW_{\gG}$ to its first treatment $A_j$, and take the last vertex $V$ that this path shares with the $W$-to-$Y$ suffix of a proper directed path from $\bA$ to $Y$. The reversed path from $A_j$ to $V$, followed by the path from $V$ to $Y$, is a proper non-causal path whose internal vertices are noncolliders in $\bF_{\gG}$. No valid set can block it, by the adjustment criterion \citep[Defs.~3--4 and Thm.~1]{zander2019}, which contradicts the assumption. The same holds in $\gD$, because latent projection preserves ancestry among observed vertices.}

The forbidden-set inclusion can be strict. With hidden $U$ and arrows $A\to U\to Y$ and $U\to Z$, the vertex $Z$ lies in $\bF_{\gG}$ but not in $\bF_{\gD}$. We compare the two tests
\begin{equation}\label{eq:app-adjustment}
\begin{aligned}
 \bZ\text{ valid in }\gG &\quad\Longleftrightarrow\quad
 \bZ\cap\bF_{\gG}=\varnothing,\quad (\bA\Perp Y\mid \bZ)_{\gH},\\
 \bZ\text{ valid in }\gD &\quad\Longleftrightarrow\quad
 \bZ\cap\bF_{\gD}=\varnothing,\quad (\bA\Perp Y\mid \bZ)_{\gH_{\gD}}.
\end{aligned}
\end{equation}

All treatments are observed, so projecting a proper directed path removes only hidden vertices. Lifting a proper directed path in $\gD$ inserts only hidden vertices and preserves properness. Thus $\bW=\bN\cap\bW_{\gG}$. The projection preserves directed ancestry among observed vertices, so $\bF_{\gD}\subseteq\bF$. Suppose a set that is valid in $\gD$ contains $Z\in\bF_{\gG}\setminus\bF_{\gD}$. Then a hidden mediator $U\in \bW_{\gG}$ is an ancestor of $Z$. Choose a proper directed path $A_i\leadsto U\leadsto Y$, $A_i\in\bA$, and a directed {path} $U\leadsto Z$. Descendants of $U$ lie outside $\bA$ {by the first step}. The prefix from $A_i$ to $U$ has no observed internal vertex: such a vertex would be in $\bW$ and ancestral to $Z$, which would put $Z$ in $\bF_{\gD}$. Let $X$ and $W$ be the first observed vertices on the {paths} from $U$ toward $Z$ and $Y$, respectively. Then $X\notin\bF_{\gD}$, $W\in \bW$, and $X\ne W$. The {paths} give $A_i\to X$ in $\gD$. After their last common hidden vertex, the suffixes form a hidden fork, giving $X\leftrightarrow W$. Consequently
\[
 A_i\to X\leftrightarrow W\leadsto Y
\]
is a path in the proper back-door graph of $\gD$. Its only collider, $X$, is activated by $Z\in \bZ$. The edge $A_i\to X$ survives deletion because $X\notin\bW$, and all other internal vertices belong to $\bW$ and are unconditioned. This contradicts validity. Every set that is valid in $\gD$ therefore avoids $\bF_{\gG}$.

It remains to compare the separation tests. Fix $\bZ$ avoiding $\bF_{\gG}$. The only vertices of $\bF_{\gG}$ in $\An(\bA,Y,\bZ)_{\gG}$ are $\bA$ and those of $\bW_{\gG}$. Indeed, a descendant of $\bW_{\gG}$ cannot be an ancestor of $\bA$ {by the first step} or of $\bZ$ because $\bZ$ avoids $\bF_{\gG}$. If it is ancestral to $Y$, it belongs to $\bW_{\gG}$ itself. Every vertex of $\An(\bA,Y,\bZ)_{\gG}$ remains ancestral to $\bA,Y,\bZ$ after proper back-door deletion: a directed {path} disrupted by a deleted arrow can terminate at its source treatment instead. The same holds in $\gD$ for the observed ones among these vertices, which form $\An(\bA,Y,\bZ)_{\gD}$ because latent projection preserves ancestor relations among observed vertices.

We obtain the restricted identity
\begin{equation}\label{eq:restricted-projection}
 \operatorname{LP}_{\An(\bA,Y,\bZ)_{\gD}}\bigl(\gH[\An(\bA,Y,\bZ)_{\gG}]\bigr)
 =\gH_{\gD}[\An(\bA,Y,\bZ)_{\gD}].
\end{equation}
Before deletion, ancestral restriction commutes with latent projection, since every hidden vertex on an underlying path is ancestral to an observed endpoint. Deleting the first arrows at observed treatments changes neither the bidirected edges of the projection nor its directed edges with a nontreatment source. For an edge $A_i\to X$ of the projection with $A_i\in\bA$, if $X\in \bW$, each underlying path starts with an edge removed in $\gG$. If $X\notin \bW$, no underlying path can start with a removed edge: otherwise $X$ would descend from a proper causal vertex. It cannot be a treatment, so being in the ancestor restriction would put it in $\bW$. This proves \cref{eq:restricted-projection}. Restriction to the relevant ancestors and projection now give
\[
 (\bA\Perp Y\mid \bZ)_{\gH}
 \quad\Longleftrightarrow\quad (\bA\Perp Y\mid \bZ)_{\gH_{\gD}}.
\]
Together with the forbidden-set arguments and \cref{eq:app-adjustment}, this proves both directions.
\end{proof}

For disjoint observed sets $\bS,\bQ$ outside $\bF$, each query $(\bA\Perp\bS\mid\bQ)$ and $(Y\Perp\bS\mid\bA,\bQ)$ has the same answer in $\gG$ and $\gH$, and likewise in $\gD$ and $\gH_{\gD}$. For the treatment query, truncate an open path at its last treatment. A path starting with a deleted arrow must meet a forbidden collider before it can reach an endpoint {outside $\bF$}. Such a collider has no {descendant outside $\bF$ that could activate it}. An activating {path} also cannot use a deleted arrow, because it would end at a forbidden descendant. For the outcome query, a deleted arrow on the path would have a conditioned noncollider as its source. An activating {path} can stop at its first conditioned treatment before using a deleted arrow. The reverse implications follow by graph inclusion.

\subsection{Variance Comparison under Addition and Deletion}
\label[appendix]{app:comparison}

We prove the two relations stated in the remark of \cref{sec:setting} (\cref{lem:comparisons}), following \citet[Section 5.1 and Lemmas 4--5]{rs2020} and \citet[Lemmas 1--2 and Proposition 2]{ssr2022}.

Let $\Sigma_{\bZ}$ be the covariance matrix of the vector influence function $(\phi_{\bZ,\ba})_{\ba\in\mathcal A}$, so that the contrast variance of \cref{sec:setting} is $V_{\bZ}^\lambda=\lambda^\top\Sigma_{\bZ}\lambda$. Since the residual term in \cref{eq:if} has mean zero given $\bA,\bZ$ and products of residual terms for different values of $\bA$ vanish,
\begin{equation*}
 \Sigma_{\bZ}
 =\operatorname{diag}_{\ba}\left\{\E\left[\frac{\sigma^2_{\bZ,\ba}}{e_{\bZ,\ba}}\right]\right\}
   +\operatorname{Cov}\bigl((m_{\bZ,\ba})_{\ba\in\mathcal A}\bigr).
\end{equation*}
The next lemma compares these matrices, and hence the variances of interventional means and of fixed contrasts.

\begin{lemma}[Two comparison operations]\label{lem:comparisons}
Let $\bZ$ be valid.
\begin{enumerate}
\item If $\bD'$ is a set of observed vertices outside both $\bZ$ and the forbidden set $\bF_{\gG}$ and $(\bA\Perp \bD'\mid \bZ)_{\gG}$, then $\bZ\cup\bD'$ is valid and $\Sigma_{\bZ}-\Sigma_{\bZ\cup\bD'}$ is positive semidefinite for every $P\in\Pc$.
\item If $\bR'\subseteq\bZ$ and $(Y\Perp \bR'\mid \bA,\bZ\setminus\bR')_{\gG}$, then $\bZ\setminus\bR'$ is valid and $\Sigma_{\bZ}-\Sigma_{\bZ\setminus\bR'}$ is positive semidefinite for every $P\in\Pc$.
\end{enumerate}
\end{lemma}

\begin{proof}
The graphical statements imply the corresponding conditional independences under every distribution. In the first case, the adjustment formulas with $\bZ\cup\bD'$ and $\bZ$ agree, since $P(\bD'\mid \bA,\bZ)=P(\bD'\mid \bZ)$. In the second, marginalizing $\bR'$ leaves the conditional outcome law unchanged, so the formulas with $\bZ\setminus\bR'$ and $\bZ$ agree. Thus the enlarged or smaller set is valid throughout the model. In the proper back-door graph, validity follows by composition and weak union for addition, and by intersection for deletion. For the latter, combine $(Y\Perp \bA\mid \bZ)_{\gH}$ with $(Y\Perp \bR'\mid \bA,\bZ\setminus\bR')_{\gH}$ to obtain $(Y\Perp (\bA,\bR')\mid \bZ\setminus\bR')_{\gH}$.

For addition, the propensity is unchanged. Let $\delta_{\ba}=m_{\bZ\cup\bD',\ba}-m_{\bZ,\ba}$, so $\E[\delta_{\ba}\mid \bZ]=0$. Conditional total variance in the contrast variance of \cref{sec:setting} gives
\begin{equation*}
 V_{\bZ}^\lambda-V_{\bZ\cup\bD'}^\lambda
 =\E\Bigl[\sum_{\ba}\frac{\lambda_{\ba}^2\delta_{\ba}^2}{e_{\bZ,\ba}}
       -\bigl(\sum_{\ba}\lambda_{\ba}\delta_{\ba}\bigr)^2\Bigr]\ge0.
\end{equation*}
The inequality is pointwise weighted Cauchy--Schwarz, since $\sum_{\ba} e_{\bZ,\ba}=1$. It holds for every real vector $\lambda$, hence gives the matrix assertion.

For deletion, the conditional mean and variance of $Y$ are unchanged, so $\sigma^2_{\bZ,\ba}=\sigma^2_{\bZ\setminus\bR',\ba}$ is fixed given $\bZ\setminus\bR'$, and $\sigma^2_{\bZ\setminus\bR',\ba}/e_{\bZ,\ba}$ is integrable because the variance for $\bZ$ is finite. Since $e_{\bZ\setminus\bR',\ba}=\E[e_{\bZ,\ba}\mid \bZ\setminus\bR']$, conditional Jensen's inequality for the convex map $t\mapsto\sigma^2_{\bZ\setminus\bR',\ba}/t$ gives
\begin{equation*}
 V_{\bZ}^\lambda-V_{\bZ\setminus\bR'}^\lambda
 =\E\Biggl[\sum_{\ba}\lambda_{\ba}^2
       \Bigl\{\E\Bigl[\frac{\sigma^2_{\bZ\setminus\bR',\ba}}{e_{\bZ,\ba}}\Bigm|\bZ\setminus\bR'\Bigr]
       -\frac{\sigma^2_{\bZ\setminus\bR',\ba}}{e_{\bZ\setminus\bR',\ba}}\Bigr\}\Biggr]\ge0.
\end{equation*}
The covariance difference is diagonal and positive semidefinite.
\end{proof}

\subsection{Distributions on the Latent Projection}
\label[appendix]{app:lift}

The next lemma turns the distributions that \cref{app:completeness} builds on $\gD$ into distributions of $\gG$.

\begin{lemma}[Distributions of $\gD$ in the model of $\gG$]\label{lem:lift}
Take a finite distribution built on $\gD$ by giving each bidirected edge an independent finite hidden parent of its two endpoints and each observed vertex a conditional distribution given its parents. It is the observed marginal of a distribution of the full DAG $\gG$ whose hidden variables may take any finite number of values, with the same intervention distributions on the observed vertices. If all observed cells are positive, finitely many strict comparisons of variances or of adjustment information also hold at a distribution of $\gG$ whose conditional probabilities are all positive.
\end{lemma}

\begin{proof}
For each directed edge of $\gD$, choose an underlying path in $\gG$. For each bidirected edge of $\gD$, choose an underlying path and its apex. Generate the independent hidden input for that edge at the apex, and route copies along the two arms. Route each observed parent value along the selected underlying path. A hidden vertex used by several routes carries their finite tuple of messages. If several independent inputs originate at the same hidden vertex, generate their tuple with the product distribution. Ignore unused parent inputs. The topological order of $\gG$ makes these assignments well defined. At each observed vertex, apply the prescribed finite conditional distribution to the delivered parent and hidden inputs. This exactly reproduces the observed joint distribution. Simultaneously replacing the mechanisms of the observed treatments by fixed values leaves the same routing valid, proving the intervention assertion. The observational containment also follows from {\citet{evans2016}}.

Routing may use deterministic hidden mechanisms. Replace each full conditional table by a mixture with an arbitrarily small full-support table on the same finite state space. Joint probabilities converge to their original values. The finitely many observed denominators used by valid adjustment sets are positive at the limit, so the variances and mutual informations are continuous there. Every prescribed strict comparison, and any nonzero causal effect, is therefore preserved for sufficiently small perturbations. The resulting positive finite distribution belongs to $\Pc$, and all its mutual informations are finite.
 Its hidden variables carry tuples and need not be binary.
\end{proof}

\section{Proofs of the Uniform Optimality Results}
\label[appendix]{app:proofs-characterization}

\subsection{Relation between the Runge and SSR Sets}
\label[appendix]{app:construction}

The next lemma characterizes the vertices outside $\bW$ adjacent to it in an ancestral augmented graph. We use it in {the proofs of \cref{thm:construction,lem:equivalent-supersets}} and in the sufficiency part of the proof of \cref{thm:common}.

\begin{lemma}[Neighbors of $\bW$ in the ancestral augmented graph]\label{lem:boundary}
Let $\bZ$ be valid, let $\bK_{\bZ}=\An(\bA,Y,\bZ)_{\gH_{\gD}}$, and let $\mathcal M=(\gH_{\gD}[\bK_{\bZ}])^{\mathrm m}$. Let $\bC_{\bZ}$ contain the endpoints outside $\bW$ reachable from $\bW$ by bidirected paths of positive length whose nonstarting vertices belong to $\bK_{\bZ}\setminus(\bW\cup\bA)$. Then $\bK_{\bZ}\cap\bF=\bW\cup\bA$ and
\begin{equation*}
 \partial_{\mathcal M} \bW=\bP_0\cup \bC_{\bZ}\cup\Pa(\bC_{\bZ})_{\gH_{\gD}}.
\end{equation*}
\end{lemma}

\begin{proof}
A descendant of a proper causal vertex cannot be ancestral to $\bA$ or $\bZ$, and if it is ancestral to $Y$, it belongs to $\bW$. This gives $\bK_{\bZ}\cap\bF=\bW\cup\bA$. All members of $\bW$ retain their directed {paths} to $Y$, and no treatment is augmented-adjacent to $\bW$, because $\bW$ is connected to $Y$ without meeting $\bZ$. To characterize $\partial_{\mathcal M}\bW$, keep the suffix of a collider path after its last vertex in $\bW$. Such a suffix cannot pass through $\bA$ or start with an outgoing arrow from $\bW$ to a forbidden vertex outside $\bW$. An incoming arrow gives a single parent edge. All other suffixes begin bidirectedly and end at a reachable collider or its parent. These alternatives give one inclusion, and their defining paths give the reverse inclusion. Parents stay in $\bK_{\bZ}$ by ancestry. They cannot belong to $\bW$ or to $\bA$.
\end{proof}

\RestateConstruction*

\begin{proof}
{The set $\bL$ is valid because a valid set exists \citep[Lem.~1 and Thm.~2]{zander2019}. By \cref{app:validity}, $\bF\cap\bK=\bF_{\gD}\cap\bK=\bA\cup\bW$.} Write $\bP_0=\Pa(\bW)_{\gD}\setminus\bF$. This set is contained in $\bL$. Also $\bL\subseteq\An(\bA,\bP_0)_{\gH_{\gD}}$: a {directed path} from a vertex of $\bL$ to $\bA$ or $Y$ can stop at its first treatment, or at the predecessor of its first vertex in $\bW${, which lies outside $\bF$}.

The separations defining $\bC$ and the addition rule of \cref{lem:comparisons} make $\bL\cup\bC$ valid. The parent of a vertex $C\in\bC$ cannot descend from a vertex of $\bW_{\gG}$, because $C$ would then be forbidden. A treatment parent would open a proper back-door path into the defining collider {path} and on to $Y$ given $\bL\cup\bC$. If the parent lies outside $\bL$, both it and $C$ are nonancestral. Appending its arrow to any open treatment path given $\bL$, or truncating that path at $C$, would contradict the eligibility of $C$. Thus every parent outside $\bL$ is treatment-separated given $\bL$. It follows that $\bL\cup\Or$ is valid.

Each N-node is nonancestral and connected to $\bA$ given $\bL$. The same holds for all its descendants by splicing an open path with a directed tail at their last intersection. Hence no descendant of an N-node belongs to $\Or$. By \cref{lem:boundary}, the boundary of $\bW$ in {$(\gH_{\gD}[\bK_{\bL\cup\Or}])^{\mathrm m}$} lies in $\Or$. Indeed, a bidirected {path} leaving $\bC$ would meet an ancestral N-node at its first vertex outside $\bC$. {Also $\bK_{\bL\cup\Or}=\bK_{\Or}$,} since $\bL\subseteq\An(\bA,\bP_0)_{\gH_{\gD}}$. Deleting $\Or$ thus separates $\bA$ from $\bW$ and proves validity of $\Or$.

On $\bK$ the valid set $\bL$ gives the ancestral augmented graph $\mathcal M=(\gH_{\gD}[\bK])^{\mathrm m}$. Let $\bC_{\bK}$ be the endpoints outside $\bW$ reachable from $\bW$ by bidirected paths of positive length whose nonstarting vertices all lie in $\bL$. By \cref{lem:boundary},
\begin{equation}\label{eq:ssr-expanded}
 \partial_{\mathcal M}\bW=\bP_0\cup\bC_{\bK}\cup\Pa(\bC_{\bK})_{\gD}=\Os.
\end{equation}
The restriction to $\bK$ retains all proper directed paths and the forbidden vertices on $\bK$. Every vertex of $\gD[\bK]$ {outside $\bF$} is ancestral, so this is exactly the construction \cref{eq:runge} in that graph. It separates $\bW$ from $\bA$ and is therefore valid. Since $\bC_{\bK}\subseteq\bC$, we have $\Os\subseteq\Or$. If $\bC$ is ancestral, then all its defining paths lie in $\bK$, so the two sets are equal. Conversely, equality implies that every vertex of $\Or$, hence every vertex of $\bC$, is ancestral.

Using $\bF_{\gD}$ instead of $\bF$ in the construction gives the same sets. The forbidden sets agree on $\bK$, which determines $\bL$ and $\bP_0$. A vertex of $\bF\setminus\bF_{\gD}$ cannot qualify as a collider. If it were separated from $\bA$ given $\bL$, composition and weak union would make its addition to $\bL$ valid in the projected graph, contradicting \cref{lem:projection}. Condition I is unchanged because the additional N-nodes under the projected convention cannot occur in a valid set.

For one treatment, $\gH[\An(A,Y)_{\gG}]$ deletes all outgoing arrows of $A$ in {$\gG[\An(A,Y)_{\gG}]$}. Moralizing and eliminating hidden vertices gives $\mathcal M$, by \cref{eq:restricted-projection}{. Here eliminating a set of vertices removes them and joins any two remaining vertices connected before elimination by a path whose internal vertices all belong to the eliminated set. Adjacency} after elimination is connection given all remaining observed vertices, which is exactly augmented adjacency. Eliminating the observed mediators next gives SSR's efficiency graph {\citep[Def.~6]{ssr2022}}, where the observed neighbors of $Y$ are precisely $\partial_{\mathcal M}\bW$.

For any valid $\bZ\subseteq\bK$, the graph $\mathcal M$ after deleting $\bZ$ separates treatments from the omitted boundary vertices $\Os\setminus\bZ$, which each touch the connected set $\bW$. Deleting $\Os$ instead blocks all exits from $\bW$. Transferring the separations to $\gG$ gives
\begin{equation}\label{eq:ssr-ancestor-ci}
 (\bA\Perp \Os\setminus\bZ\mid\bZ)_{\gG},
 \qquad (Y\Perp \bZ\setminus\Os\mid\bA,\Os)_{\gG}.
\end{equation}
Add $\Os\setminus\bZ$ and then delete $\bZ\setminus\Os$ in \cref{lem:comparisons} to obtain the variance comparison.
\end{proof}

\subsection{Reduction to Runge's Set}
\label[appendix]{app:completeness}

\begin{NoHyper}%
\RestateCompleteness*
\end{NoHyper}

We prove \cref{thm:completeness} in three steps (\cref{lem:missing,lem:propensity,lem:equivalent-supersets}), without assuming Condition I or II.

\begin{lemma}[Equivalent supersets]\label{lem:equivalent-supersets}
If $\bZ\in\Zc$, $\Or\subseteq \bZ$, and $(\bA\Perp \bZ\setminus\Or\mid\Or)_{\gG}$, then
\[
 (Y\Perp \bZ\setminus\Or\mid \bA,\Or)_{\gG}.
\]
The vector influence functions for $\bZ$ and $\Or$ are equal almost surely under every $P\in\Pc$.
\end{lemma}

\begin{proof}
The proof of \cref{thm:construction} shows that every vertex of $\Or$ is either in $\bL$ or separated from $\bA$ given $\bL$. An N-node $N\in \bN_0$ fails \cref{eq:eligible-collider}, so it is a nonancestor of $\bA,Y$ and is connected to $\bA$ given $\bL$. Every directed descendant of $N$ is also a nonancestor and remains connected to $\bA$ given $\bL$: join an {open} $\bA$--$N$ path to a directed {path} from $N$ to that descendant at their last intersection. The joining vertex is an unconditioned noncollider, and no descendant of $N$ lies in $\bL$. Consequently
\begin{equation}\label{eq:no-boundary-ancestors}
 \bN_0\cap\An(\bA,Y,\Or)_{\gD}=\varnothing.
\end{equation}

By contraction these descendants remain connected to $\bA$ given $\bL\cup\Or$. Dropping $\bL$ only restores vertices in the same ancestral augmented graph, so they remain connected given $\Or$. Thus no member of $\bZ\setminus\Or$ can descend from $\bN_0$ under the assumed treatment separation. \Cref{eq:no-boundary-ancestors} excludes such descendants from $\bA,Y,\Or$ as well. Consequently $\bN_0$ is absent from $\bK_{\bZ}=\An(\bA,Y,\bZ)_{\gH_{\gD}}$.

Apply \cref{lem:boundary} to this valid $\bZ$. Its set $\bC_{\bZ}$ is contained in $\bC$: otherwise the first vertex outside $\bC$ along a defining path would be an N-node in $\bK_{\bZ}$. Hence $\partial_{\mathcal M} \bW\subseteq\Or$. Since $\bW$ is connected to $Y$, conditioning on $\bA,\Or$ separates $Y$ from $\bZ\setminus\Or$ in $\mathcal M$. Transfer from $\gH_{\gD}$ to $\gD$ (\cref{app:validity}) and then to $\gG$ gives the asserted outcome separation.

The two separations make the treatment propensities and conditional outcome distributions identical with $\bZ$ and with $\Or$. Their means, residuals, and influence functions therefore agree.
\end{proof}

The next two lemmas construct distributions at which a valid set that omits a vertex of $\Or$, or that adds vertices not separated from the treatment, is strictly worse. Each is a distribution of the full DAG $\gG$ by \cref{lem:lift}, not merely one that satisfies the conditional independences of $\gD$. The same distributions give the necessity of Conditions I and II in \cref{app:common}.

\begin{figure}[t]
\centering
\begingroup
\figurefont
\begin{tikzpicture}[x=1cm,y=1cm,
 v/.style={circle,draw,fill=white,minimum size=6mm,inner sep=1pt,font=\small},
 u/.style={v,dashed,fill=black!8},ar/.style={-Stealth,line width=.6pt}]
\node[v,draw=optblue,fill=optpale] (R) at (0,0) {$R$};
\node[v,draw=optblue,fill=optpale] (S) at (2,0) {$C_1$};
\node[v] (Y) at (4,0) {$Y$};
\node[u] (U0) at (1,1.5) {$U_0$};
\node[u] (U1) at (3,1.5) {$U_1$};
\node[v] (A) at (5,1.5) {$A$};
\draw[ar] (U0)--(R);\draw[ar] (U0)--(S);
\draw[ar] (U1)--(S);\draw[ar] (U1)--(Y);\draw[ar] (A)--(Y);
\node[font=\small] at (2.5,-.75) {$R=U_0\varepsilon_R,\quad C_1=U_0U_1\varepsilon_{C_1},\quad T=U_1$};
\end{tikzpicture}
\endgroup
\caption{A short noisy-parity construction for \cref{lem:missing}. Independent fair signs $U_0,U_1$ hide the signal $T$. Independent sign noises $\varepsilon_R,\varepsilon_{C_1}$, also independent of the roots, have mean $\rho\in(0,1)$; they are local noise, not additional shared causes. Randomized treatment has $p_a=P(A=a)\in(0,1)$, and $P(Y=1\mid A,T)=\mu_A+bT$ with $b\ne0$ and $0<\mu_a\pm b<1$. Neither $R$ nor $C_1$ predicts $T$ alone, but their product does, so dropping one path variable can strictly increase the variance (calculation in the proof of \cref{lem:missing}). The proof extends this mechanism along a longer collider path and turns it into a distribution of the full DAG $\gG$ (\cref{lem:lift}).}
\label{fig:parity}
\end{figure}
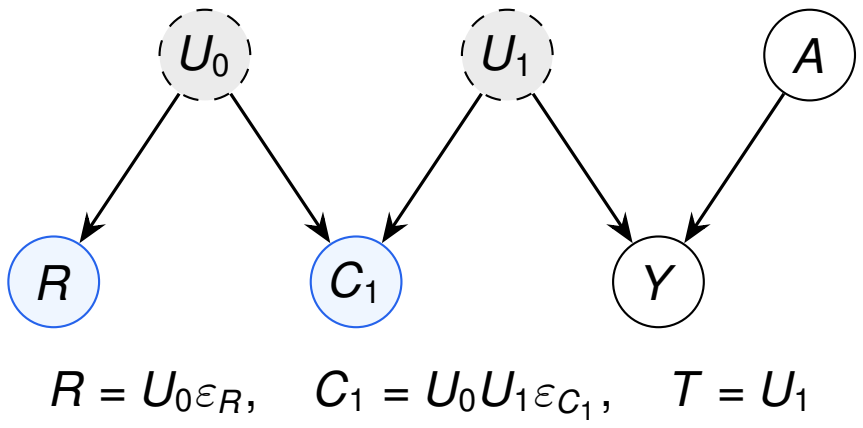

\begin{lemma}[A missing vertex of $\Or$]\label{lem:missing}
If $\bZ\in\Zc$ and $\Or\nsubseteq \bZ$, then there is a positive finite $P\in\Pc$ such that $V_{\Or}(P,\ba)<V_{\bZ}(P,\ba)$ for every $\ba\in\mathcal A$. For each fixed nonzero $\lambda$, there is also such a distribution with $V_{\Or}^\lambda(P)<V_{\bZ}^\lambda(P)$.
\end{lemma}

\begin{proof}
The definition of $\Or$ in \cref{eq:runge} supplies an omitted vertex $R\in\Or\setminus \bZ$ and a path to $W\in \bW$ of one of the following types
\[
 R\to W,\qquad
 R\leftrightarrow C_1\leftrightarrow\cdots\leftrightarrow C_k\leftrightarrow W,
 \qquad
 R\to C_1\leftrightarrow\cdots\leftrightarrow C_k\leftrightarrow W.
\]
In the second type $k$ may be zero, and in the third $k\ge1$. All internal $C_i$ can be chosen in $\bZ\cap\Or$: along any defining path, take its last omitted vertex before reaching $\bW$ as the new start. The vertices before $W$ lie outside $\bF_{\gG}$, so they are disjoint from the internal vertices of a proper directed path $A_i\leadsto W\leadsto Y$ with $A_i\in\bA$.

Replace each bidirected edge of the displayed path by an independent hidden root with the two endpoints as children. Encode each bit $x$ by its sign $s_x=2x-1$. To make a noisy copy, take the input sign. To make a noisy parity, multiply the two input signs. In either case, flip the resulting sign with probability $1/4$, independently of the inputs and of all other flips. The conditional mean of the output is $\rho$ times the sign before the flip, with $\rho=1/2$. \Cref{fig:parity} illustrates the shortest chain with an internal collider. On the direct-parent path take $R$ fair and a signal $T=s_{R}$. On the bidirected-starting path, use independent fair hidden roots $U_0,\ldots,U_k$, let $R$ be a noisy copy of $U_0$, let each $C_i$ be a noisy parity of $U_{i-1},U_i$, and take $T=s_{U_k}$. On the directed-starting path take $R$ fair, let $C_1$ be a noisy parity of $R,U_1$, continue the parity chain, and take $T=s_{U_k}$. For
\[
 \bQ=\{R,C_1,\ldots,C_k\}
\]
the distribution satisfies
\begin{equation}\label{eq:parity-law}
 \E[T\mid \bQ]=\kappa\prod_{X\in \bQ}s_{X},
 \qquad T\text{ independent of every proper subset of }\bQ,
\end{equation}
where $\kappa=1$ in the direct-parent case, $\rho^{k+1}$ in the bidirected-starting case, and $\rho^k$ in the directed-starting case. For the latter two cases this follows by summing the independent roots in
\[
 P(\bQ=\mathbf q,T=t)=2^{-(|\bQ|+1)}
       \Bigl(1+\kappa t\prod_{X\in \bQ}s_{q_{X}}\Bigr).
\]

Randomize the treatment vertices independently, ignoring all graphical parents, with positive probabilities on their prescribed alphabets. Write $p_{\ba}$ for the resulting product law. Send a nonconstant function of the starting treatment $A_i$ taking values in $[-1,1]$ through positive noisy channels along {the $A_i$-to-$W$ prefix of the chosen proper directed path}. At $W$, use the binary conditional probability $1/2+s_{\rm pred}/8+T/4$, where $s_{\rm pred}$ is the {sign} of the predecessor of $W$ on {that path}, or the selected bounded function if that predecessor is $A_i$. Copy noisily from $W$ to $Y$. Set every other observed vertex outside $\bF_{\gG}$ to independent noise and ignore its other inputs. All tables are positive and the treatment effect is nonzero. For nonzero constants determined by the copying channels,
\[
 \E[Y\mid \bA=\ba,\bZ]=\mu_{\ba}+b\E[T\mid \bZ],\qquad b\ne0,
\]
and likewise with $\Or$ in place of $\bZ$. The observed vertices outside $\bF_{\gG}$ are independent of $\bA$. Since $\bZ$ misses $R$ while $\Or$ contains $\bQ$, \cref{eq:parity-law} gives
\[
 \E[T\mid \bZ]=0,\qquad
 \Var(\E[T\mid\Or])=\kappa^2.
\]
Conditional total variance yields
\begin{equation}\label{eq:strict-precision}
 V_{\bZ}(P,\ba)-V_{\Or}(P,\ba)
 =(p_{\ba}^{-1}-1)b^2\kappa^2>0.
\end{equation}
For the shortest chain of \cref{fig:parity}, a path that starts with a bidirected edge and has $k=1$, \cref{eq:parity-law} reads
\[
 \E[T\mid R]=\E[T\mid C_1]=0,\qquad \E[T\mid R,C_1]=\rho^2 s_Rs_{C_1},
\]
and \cref{eq:strict-precision} with $\bZ=\{C_1\}$ gives $V_{\{C_1\}}(P,\ba)-V_{\{R,C_1\}}(P,\ba)=(p_{\ba}^{-1}-1)b^2\rho^4>0$.

For a fixed contrast, the same calculation for the contrast variance of \cref{sec:setting} gives
\begin{align}
 V_{\bZ}^\lambda-V_{\Or}^\lambda&=b^2\kappa^2 c_\lambda(p),\label{eq:strict-contrast}\\
 c_\lambda(p)&=\sum_{\ba}\frac{\lambda_{\ba}^2}{p_{\ba}}
                    -\Bigl(\sum_{\ba}\lambda_{\ba}\Bigr)^2.\nonumber
\end{align}
Weighted Cauchy--Schwarz gives $c_\lambda(p)\ge0$, with equality exactly when $\lambda=(\sum_{\ba}\lambda_{\ba})p$. For $\lambda\ne0$ there is at most one such interior probability vector. Since the product laws contain more than one positive vector, we can choose one with strict inequality. For a nonzero sum-zero contrast, the coefficient is positive for every positive $p$. Finally \cref{lem:lift} gives a distribution of $\gG$ with the same strict comparisons.
\end{proof}

\begin{lemma}[Additions not separated from the treatment]\label{lem:propensity}
If $\bZ'\subsetneq \bZ$ are valid and $(\bA\notperp \bZ\setminus \bZ'\mid \bZ')_{\gG}$, then $\bZ$ is strictly worse than $\bZ'$ at some distribution and some $\ba\in\mathcal A$. For every fixed $\lambda\ne0$, it is strictly worse at some distribution under $V^\lambda$ as well.
\end{lemma}

\begin{proof}
Choose a positive faithful finite law on the ancestral DAG of $\bA,\bZ$, using the prescribed treatment alphabets \citep{meek1995}. It preserves the stated dependence. This DAG excludes $Y$, which is ancestral to neither a treatment nor a vertex {outside $\bF_{\gG}$}. Complete the law with independent full-support finite kernels at the remaining vertices, taking $Y$ to have positive variance $v$. All joint propensities are positive, and at least one $e_{\bZ,\ba}$ varies with $\bZ\setminus\bZ'$ given $\bZ'$. The outcome regression is constant for every valid set. Thus conditional Jensen's inequality gives
\[
 V_{\bZ}(P,\ba)-V_{\bZ'}(P,\ba)
 =v\E\left[\E[e_{\bZ,\ba}^{-1}\mid\bZ']-e_{\bZ',\ba}^{-1}\right]\ge0,
\]
strictly for each varying assignment.

To target a prescribed $\ba$, permute the levels at each treatment vertex to move a varying assignment to $\ba$. This preserves the DAG factorization and all alphabet and positivity requirements. For any fixed nonzero $\lambda$, choose $\ba$ with $\lambda_{\ba}\ne0$. The contrast variance difference is the sum of the differences above weighted by $\lambda_{\ba}^2$, so it is strict.
\end{proof}

\begin{proof}[Proof of \cref{thm:completeness}]
First fix the criterion $\Uc_{\rm NP}$ for all interventional means. If a valid $\bZ$ omits any member of $\Or$, \cref{lem:missing} supplies a distribution in $\Pc$ at which $\Or$ has strictly smaller variance for every $\ba\in\mathcal A$. Hence $\bZ\notin\Uc_{\rm NP}$. If $\Or\subseteq \bZ$ but $(\bA\notperp \bZ\setminus\Or\mid\Or)_{\gG}$, both sets are valid and \cref{lem:propensity} supplies a distribution and an $\ba\in\mathcal A$ at which $\Or$ has strictly smaller variance. This again excludes $\bZ$. Thus
\[
 \Uc_{\rm NP}\subseteq\Ec
 =\{\bZ\in\Zc:\Or\subseteq \bZ,\ (\bA\Perp \bZ\setminus\Or\mid\Or)_{\gG}\}.
\]
Every $\bZ\in\Ec$ has the same vector influence function as $\Or$ under every distribution in $\Pc$, by \cref{lem:equivalent-supersets}. Consequently, if any $\bZ$ is uniformly optimal, then $\Or$ is uniformly optimal as well; if $\Or$ is uniformly optimal, every member of $\Ec$ is. Since $\Or\in\Ec$, the collection $\Uc_{\rm NP}$ is empty or exactly $\Ec$, according as $\Or$ is not or is uniformly optimal.

Now fix any specified $\lambda\ne0$, without allowing it to depend on the distribution. The contrast parts of \cref{lem:missing,lem:propensity} exclude the same valid sets: each supplies a positive finite distribution with a strict contrast-variance improvement. In the first lemma the randomized treatment probabilities can be chosen to avoid cancellation in \cref{eq:strict-contrast}, and in the second a varying propensity is assigned to a value $\ba$ with $\lambda_{\ba}\ne0$. Equality of the vector influence functions in \cref{lem:equivalent-supersets} implies equality of their fixed linear combinations. The same argument therefore gives $\Uc_\lambda\subseteq\Ec$, so $\Uc_\lambda$ is empty or exactly $\Ec$, according as $\Or\notin\Uc_\lambda$ or $\Or\in\Uc_\lambda$.
\end{proof}

\RestateDefeat*

\begin{proof}
A valid set that outperforms $\Or$ in the variance of an interventional mean at one distribution in $\Pc$ contradicts $\Or\in\Uc_{\rm NP}$. By \cref{thm:completeness}, $\Uc_{\rm NP}$ is therefore empty. For any specified $\lambda\ne0$, outperforming $\Or$ in the contrast variance likewise excludes $\Or$ from $\Uc_\lambda$, and \cref{thm:completeness} makes that collection empty. That set need not outperform $\Or$ at every distribution.
\end{proof}

\subsection{Graphical Characterization of Uniform Optimality}
\label[appendix]{app:common}

\begin{NoHyper}
\RestateCharacterization*
\end{NoHyper}

Define the treatment-dependent members of $\Or$ outside $\bP_0$ by
\[
 \bE_*=\{O\in\Or\setminus\bP_0:(\bA\notperp O\mid\Or\setminus\{O\})_{\gD}\}.
\]

\begin{lemma}[Consequence of Condition II]\label{lem:ii}
If Condition II holds, then for every valid $\bZ$,
\begin{equation}\label{eq:core-separation}
 (\bA\Perp ((\bP_0\cup\bE_*)\setminus\bZ)\mid\bZ)_{\gG}.
\end{equation}
\end{lemma}

\begin{proof}
Repeated graphical intersection of the defining separations gives
\begin{equation}\label{eq:core-independent}
 (\bA\Perp (\Or\setminus(\bP_0\cup\bE_*))\mid\bP_0\cup\bE_*)_{\gD}.
\end{equation}
Condition II and weak union imply $\bE_*\subseteq\Os$. Every omitted member of $\bP_0\cup\bE_*$ is therefore adjacent to $\bW$ in the ancestral augmented graph for $\bZ$, by \cref{eq:ssr-expanded}. After deleting $\bZ$, it is in the $Y$ component, which contains no treatment by validity. {For such a member $O$, restricting to the augmented graph of $\gH_{\gD}[\An(\bA,O,\bZ)_{\gH_{\gD}}]$} and then transferring to $\gG$ gives the required separation. Composition combines the individual separations.
\end{proof}

\begin{proof}[Proof of \cref{thm:common}]
(Sufficiency) Assume Conditions I and II, fix valid $\bZ$ and define
\[
 \bD_{\bZ}=\{O\in\Or\setminus \bZ:(\bA\Perp O\mid \bZ)_{\gG}\},
 \qquad \bZ^+=\bZ\cup \bD_{\bZ},
 \qquad \bB_{\bZ}=\Or\cap \bZ^+,
\]
so that $\bZ^+\setminus\bB_{\bZ}=\bZ\setminus\Or$.
Composition gives $(\bA\Perp \bD_{\bZ}\mid \bZ)_{\gG}$, so $\bZ^+$ is valid and improves $\bZ$ by \cref{lem:comparisons}. \Cref{lem:ii} gives $\bP_0\cup\bE_*\subseteq \bB_{\bZ}$. Weak union in \cref{eq:core-independent} therefore gives
\begin{equation}\label{eq:final-addition-ci}
 (\bA\Perp (\Or\setminus \bB_{\bZ})\mid \bB_{\bZ})_{\gG}.
\end{equation}
We next prove the outcome separation
\begin{equation}\label{eq:middle-deletion-ci}
 (Y\Perp (\bZ\setminus\Or)\mid \bA,\bB_{\bZ})_{\gG}.
\end{equation}

Use $\bK_{\bZ^+}=\An(\bA,Y,\bZ^+)_{\gH_{\gD}}$ and $\mathcal M=(\gH_{\gD}[\bK_{\bZ^+}])^{\mathrm m}$. Consider the component of $Y$ in $\mathcal M$ after $\bZ^+$ is deleted. It contains no vertex of $\Or\setminus \bZ^+$. Otherwise, for such a vertex $O$, the separation of $\bA$ from this component implies $(\bA\Perp O\mid \bZ^+)_{\gH_{\gD}}$. {The augmented graph of $\gH_{\gD}[\An(\bA,O,\bZ^+)_{\gH_{\gD}}]$, which tests that query,} is a subgraph of $\mathcal M$, so the implication is valid. Transfer to $\gG$ and contraction with $(\bA\Perp \bD_{\bZ}\mid \bZ)_{\gG}$ imply $(\bA\Perp O\mid \bZ)_{\gG}$, contrary to the definition of $\bD_{\bZ}$.

Suppose \cref{eq:middle-deletion-ci} fails. Its separation test has the same ancestral augmented graph $\mathcal M$, because $\bB_{\bZ}\cup (\bZ\setminus\Or)=\bZ^+$. Thus a path from $Y$ to $\bZ\setminus\Or$ avoiding $\bA,\bB_{\bZ}$ leaves the component of $Y$ through a vertex of $\bZ\setminus\Or$. Apply \cref{lem:boundary} to $\bZ^+$. If $\bC_{\bZ^+}\subseteq \bC$, then $\partial_{\mathcal M} \bW\subseteq\Or$. A vertex in $\partial_{\mathcal M}\bW$ outside $\bZ^+$ would lie in the component of $Y$ and in $\Or\setminus \bZ^+$, contradicting the preceding paragraph. Therefore $\partial_{\mathcal M} \bW\subseteq \bB_{\bZ}$, so the component of $Y$ is $\bW$ and has no neighbor in $\bZ\setminus\Or$. This contradiction proves $\bC_{\bZ^+}\setminus \bC\ne\varnothing$.

Choose a defining bidirected path from $\bW$ to $\bC_{\bZ^+}\setminus \bC$ and let $N$ be its first vertex outside $\bC$. Every preceding internal collider $C_i$ belongs to $\bC$ and is augmented-adjacent to $\bW$. It must belong to $\bB_{\bZ}$, since otherwise it is a vertex of $\Or\setminus\bZ^+$ in the component of $Y$. The vertex $N$ is outside $\Or$: every member of $\Or$ satisfies \cref{eq:eligible-collider} by the proof of \cref{thm:construction}, so the defining path would extend and put $N$ in $\bC$. Hence $N\in \bN_0$. It is nonancestral to $\bA,Y$, since an ancestral vertex outside $\bF_{\gG}$ satisfies \cref{eq:eligible-collider}. Since $N\in \bK_{\bZ^+}$, it follows that $N\in\An(\bZ^+)_{\gH_{\gD}}$. Adding $N$ to $\bZ^+$ therefore does not enlarge $\bK_{\bZ^+}$. It only deletes one more vertex from $\mathcal M$. Thus $\bZ^+\cup\{N\}$ is valid in $\gD$, and hence in $\gG$ by \cref{lem:projection}. It contains $N$ and every internal collider on the selected path, contradicting Condition I. Hence \cref{eq:middle-deletion-ci} holds.

The three comparison steps are
\[
 \bZ\ \longrightarrow\ \bZ^+\ \longrightarrow\ \bB_{\bZ}\ \longrightarrow\ \Or.
\]
The first adds variables separated from treatment. The second deletes $\bZ\setminus\Or$, which is separated from the outcome given $\bA,\bB_{\bZ}$ by \cref{eq:middle-deletion-ci}. In particular $\bB_{\bZ}$ is valid. The third adds $\Or\setminus \bB_{\bZ}$, separated from treatment by \cref{eq:final-addition-ci}. \Cref{lem:comparisons} applies to all three steps and gives $\Sigma_{\Or}\preceq\Sigma_{\bZ}$ for every $P\in\Pc$. Thus $\Or$ is optimal for every interventional mean and for every fixed nonzero contrast, and by \cref{thm:completeness}, $\Uc_{\rm NP}$ and $\Uc_\lambda$ are exactly $\Ec$.

(Necessity) Suppose Condition I fails. There are an N-node $N\in \bN_0$, a bidirected path $N\leftrightarrow C_1\leftrightarrow\cdots\leftrightarrow C_k\leftrightarrow W$, and a valid $\bZ_*$ containing $\bQ=\{N,C_1,\ldots,C_k\}$. Apply the distribution of \cref{lem:missing} for a path that starts with a bidirected edge, with $N$ in the place of $R$. Now $\Or$ misses $N$, while $\bZ_*$ contains all of $\bQ$. \Cref{eq:strict-precision} gives
\[
 V_{\Or}(P,\ba)-V_{\bZ_*}(P,\ba)
 =(p_{\ba}^{-1}-1)b^2\rho^{2(k+1)}>0
\]
for every $\ba\in\mathcal A$. For each specified $\lambda\ne0$, choose $p$ with $c_\lambda(p)>0$ in \cref{eq:strict-contrast}. \Cref{lem:lift} gives the same strict comparisons at a distribution of $\gG$. Hence $\Or\notin\Uc_{\rm NP}$ and $\Or\notin\Uc_\lambda$.

If Condition II fails, \cref{eq:ii} gives $(\bA\notperp \Or\setminus\Os\mid\Os)_{\gG}$. Both sets are valid and $\Os\subseteq\Or$, so \cref{lem:propensity} supplies a distribution at which $\Os$ outperforms $\Or$ for each criterion. By \cref{thm:completeness}, $\Uc_{\rm NP}$ and $\Uc_\lambda$ are then empty whenever either condition fails.

The branch of Runge's original statement for a unique valid set is redundant here. With only one valid set, $\Os=\Or$, so Condition II holds. A failure of Condition I would supply a valid set containing $N\notin\Or$, contradicting uniqueness. This proves \cref{eq:main}. Allowing infinite adjustment information in $\Pc$ has no effect: sufficiency uses only finite variances, and necessity uses positive finite distributions.

Finally, $\Os\in\Ec$ requires $\Or\subseteq\Os$, which together with $\Os\subseteq\Or$ is equality. Conversely, if $\Os=\Or$, one is uniformly optimal exactly when the other is. This proves the last statement of \cref{thm:common}.
\end{proof}

\subsection{Equivalence with Adjustment Information}
\label[appendix]{app:information}
\label[appendix]{sec:pointwise}

Runge's criterion for $\Or$ is the adjustment information. \citet{runge2021} defines it for a single treatment, and we use the same formula for joint interventions,
\begin{equation*}
J_{\bZ}(P)=I_P(\bZ;Y\mid \bA)-I_P(\bA;\bZ),
\end{equation*}
where the first term measures information about the outcome given the treatments, and the second penalizes information about the treatments. The treatments take finitely many values, so $I_P(\bA;\bZ)\le H_P(\bA)<\infty$ and $J_{\bZ}(P)$ is well defined in $(-\infty,\infty]$ for every $P\in\Pc$ and $\bZ\in\Zc$. Let $\Uc_J=\bigcap_{P\in\Pc}\argmax_{\bZ\in\Zc}J_{\bZ}(P)$.

\begin{restatable}[Uniformly optimal sets for adjustment information]{corollary}{RestateInformation}\label{cor:information}
$\Uc_J=\Uc_{\rm NP}$: adjustment information has the uniformly optimal sets characterized in \cref{thm:common}.
\end{restatable}

To state Condition II of \citet[Thm.~3]{runge2021} precisely, take $\bA=\{A\}$ in the definition of $\bE_*$. Runge's original Condition II requires each $O\in \bE_*$ to have either a direct bidirected edge to $\bW$, or a collider path
\[
 O\mathbin{*\!\to}C_1\leftrightarrow\cdots
 \leftrightarrow C_k\leftrightarrow W,
 \quad C_i\in \bC\cap \bL,\quad W\in \bW,
\]
where the first edge is directed from $O$ or bidirected. We prove its equivalence to the single separation stated in the main text.

\begin{lemma}[Condition II]\label{lem:ii-singleton}
Runge's original Condition II holds exactly when $\bE_*\subseteq\Os$, or equivalently when
\[
 (A\Perp (\Or\setminus\Os)\mid\Os)_{\gG}.
\]
\end{lemma}

\begin{proof}
Since $\Or$ is valid, contraction in $\gH_{\gD}$ implies that $\bP_0\cup\bE_*$ is valid. Each $O\in \bE_*$ remains connected to $A$ given $(\bP_0\cup\bE_*)\setminus\{O\}$: otherwise contraction with \cref{eq:core-independent}, followed by weak union, contradicts the definition of $\bE_*$.

Assume the original Condition II and suppose $\bE_*$ contains a nonancestor of $A,Y$. Choose such an $O$ with no proper descendant{, that is, no descendant other than itself,} among the nonancestral members of $\bE_*$. It has no proper descendant in $\bP_0\cup\bE_*$, because $\bP_0$ and the other ancestral members cannot descend from a nonancestor. Thus $O$ is a directed sink in $\gH_{\gD}[\bK_{\bP_0\cup\bE_*}]$, where $\bK_{\bP_0\cup\bE_*}=\An(A,Y,\bP_0\cup\bE_*)_{\gH_{\gD}}$. In $(\gH_{\gD}[\bK_{\bP_0\cup\bE_*}])^{\mathrm m}$, the retained treatment connection supplies a path from $A$ to $O$ avoiding $(\bP_0\cup\bE_*)\setminus\{O\}$. Let $X$ precede $O$ on this path. The collider path that gives the last edge of the augmented graph ends with an arrowhead at $O$, because $O$ is a sink. Condition II supplies an outcome-side collider path from $O$ through ancestral colliders. Its first edge must also have an arrowhead at $O$: a directed edge from $O$ toward an ancestor of $A,Y$ would make $O$ ancestral. Concatenating at $O$ and removing loops makes $X$ augmented-adjacent to $\bW$. The component of $A$ after deleting $\bP_0\cup\bE_*$ therefore reaches $\bW$, and hence $Y$, contradicting validity of $\bP_0\cup\bE_*$. We conclude $\bE_*\subseteq \bL$.

For an ancestral $O\in \bE_*$, its Condition-II path places it in $\bC_{\bK}$ or $\Pa(\bC_{\bK})_{\gD}$. By \cref{eq:ssr-expanded}, it belongs to $\Os$. Conversely, if $O\in \bE_*\cap\Os$, it is outside $\bP_0$ and its defining path in $\bC_{\bK}\cup\Pa(\bC_{\bK})_{\gD}$ is the required attachment. If a prepended parent repeats a vertex on that path, truncate at its first occurrence. This proves equivalence of the original condition and $\bE_*\subseteq\Os$.

Since $\bP_0\subseteq\Os\subseteq\Or$, the latter inclusion means that every $O\in\Or\setminus\Os$ is separated from $A$ given the other vertices of $\Or$. Graphical intersection combines these separations into $(A\Perp \Or\setminus\Os\mid\Os)_{\gD}$, and weak union proves the converse. Projection transfers this statement to $\gG$.

\end{proof}

The proof repeats, for the adjustment information $J_{\bZ}$, the comparisons of \cref{lem:comparisons} and the distributions of \cref{lem:missing,lem:propensity}.

\begin{proof}
All comparisons of adjustment information quantify over $\Pc$. A value may be $+\infty$, so we write each comparison as a sum of nonnegative terms. The chain rule for mutual information holds with infinite terms, and every treatment term is finite.

First, each graphical operation of \cref{lem:comparisons} has a corresponding comparison of adjustment information. For addition, $(\bA\Perp \bD'\mid \bZ)_{\gG}$ gives
\[
 J_{\bZ\cup \bD'}=J_{\bZ}+I(\bD';Y\mid \bA,\bZ)\ge J_{\bZ}.
\]
For deletion, $(Y\Perp \bR'\mid \bA,\bZ\setminus\bR')_{\gG}$ gives
\[
 J_{\bZ\setminus\bR'}=J_{\bZ}+I(\bA;\bR'\mid \bZ\setminus\bR')\ge J_{\bZ}.
\]%
Hence the three steps in the sufficiency part of the proof of \cref{thm:common} establish $J_{\Or}\ge J_{\bZ}$ for every valid $\bZ$ when Conditions I and II hold. The same two operations applied to \cref{eq:ssr-ancestor-ci} give the ancestral comparison
\[
 J_{\Os}
 =J_{\bZ}+I(\Os\setminus \bZ;Y\mid \bA,\bZ)
   +I(\bA;\bZ\setminus\Os\mid\Os)\ge J_{\bZ}
 \qquad(\bZ\in\Zc,\ \bZ\subseteq \bK).
\]

Second, consider the distribution of \cref{lem:missing}. Treatment is randomized and the omitted vertex makes $\bZ$ independent of the signal $T$, whereas $\Or$ retains it. Thus $J_{\bZ}=0$ and $J_{\Or}=I(\Or;Y\mid \bA)>0$. For the valid sets $\bZ'\subsetneq\bZ$ and the distribution of \cref{lem:propensity}, $(Y\Perp (\bN\setminus\bF_{\gG})\mid \bA)_P$, and therefore
\[
 J_{\bZ'}-J_{\bZ}=I(\bA;\bZ\setminus \bZ'\mid \bZ')>0.
\]
After \cref{lem:lift} these distributions are positive and finite, so all terms are finite and the comparisons are strict. Every set of $\Uc_J$ must therefore contain $\Or$ and have its additional vertices separated from the treatment given $\Or$. For such a set $\bZ$, \cref{lem:equivalent-supersets} also gives the separation from the outcome, so the chain rule yields
\[
 J_{\bZ}
 =J_{\Or}+I(\bZ\setminus\Or;Y\mid \bA,\Or)
  -I(\bA;\bZ\setminus\Or\mid\Or)=J_{\Or}.
\]%
Consequently $\Uc_J$ is empty or exactly $\Ec$.

Finally, if Condition I fails, the distribution used for Condition I in the proof of \cref{thm:common} gives $J_{\Or}=0<J_{\bZ_*}$ for the valid set $\bZ_*$ chosen there. If Condition II fails, the distribution of \cref{lem:propensity} gives $J_{\Os}>J_{\Or}$. Thus $\Uc_J$ is nonempty under the same two conditions as $\Uc_{\rm NP}$, and then both equal $\Ec$, so $\Uc_J=\Uc_{\rm NP}$. It also extends \cref{cor:defeat} to adjustment information: outperforming $\Or$ in adjustment information at one distribution makes $\Uc_J$, $\Uc_{\rm NP}$ and $\Uc_\lambda$ empty.
\end{proof}

\section{Computational Complexity and Algorithms}
\label[appendix]{app:proofs-algorithms}

Condition I asks whether given vertices lie together in a valid adjustment set. For a path $N\leftrightarrow C_1\leftrightarrow\cdots\leftrightarrow C_k\leftrightarrow W$ as in Condition I, we call $N,C_1,\ldots,C_k$ its \emph{required vertices}, and we say that the path \emph{violates} Condition I if a valid adjustment set contains them. The next lemma answers the question with one validity test in the proper back-door graph $\gH$ of $\gG$.

\begin{lemma}[Lem.~1 and Thm.~2 in \citealp{zander2019}]\label{lem:completion}
For $\bQ\subseteq\bN\setminus\bF_{\gG}$, let $\Gamma(\bQ)=(\bN\setminus\bF_{\gG})\cap\An(\bA,Y,\bQ)_{\gH}$ consist of the observed ancestors of $\bA$, $Y$ and $\bQ$ outside $\bF_{\gG}$ in the proper back-door graph. Then a valid adjustment set containing $\bQ$ exists if and only if $\Gamma(\bQ)$ is valid.
\end{lemma}

Hence one validity test of $\Gamma(\bQ)$ decides whether the vertices of $\bQ$ lie together in a valid adjustment set. No enumeration of adjustment sets is needed. An invalid $\bQ$ can still have a valid $\Gamma(\bQ)$. For $\bQ=\varnothing$, the test decides whether the graph admits any valid joint adjustment set. In this case $\Gamma(\varnothing)=\bL$ (\cref{sec:constructions}), since the proper back-door graph deletes only arrows out of treatments and so keeps the ancestors of $\bA$ and $Y$.

\subsection{Hardness of Testing Condition I}
\label[appendix]{app:complexity}

\RestateComplexity*

The input is the full DAG with its observed vertex and treatment sets. Hidden vertices count toward its size. Throughout this appendix, $\gH$ and $\bF_{\gG}$ are defined using proper directed paths from $\bA$ to $Y$.

\begin{proof}
A failure of Condition I has a certificate of polynomial size: a simple bidirected path as in Condition I and a valid adjustment set that contains its required vertices. The latent projection, the sets $\Or$, $\bC$ and $\bN_0$, whether the path is as in Condition I, and the validity of the set in $\gG$ are computed or checked in polynomial time. Thus deciding whether Condition I fails is in NP. The assumptions on the input, including $\Zc\ne\varnothing$, are also checked in polynomial time. For the latter, use \cref{lem:completion} with $\bQ=\varnothing$.

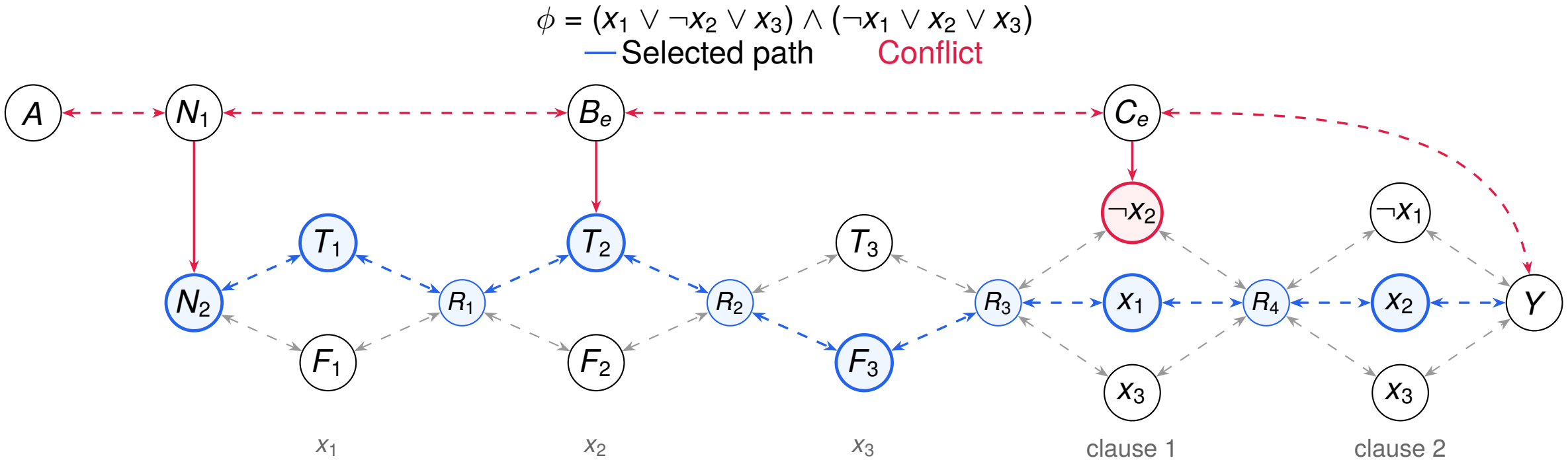
\begin{figure}[t]
\centering
\begingroup
\figurefont
\tikzset{
  sv/.style={circle,draw,fill=white,inner sep=.5pt,minimum size=5.6mm,font=\footnotesize},
  sb/.style={circle,draw,fill=black!6,inner sep=.5pt,minimum size=4.6mm,font=\scriptsize},
  spick/.style={sv,draw=optblue,fill=optpale,line width=.9pt},
  sbad/.style={sv,draw=failred,fill=failpale,line width=.9pt},
  sbi/.style={{Stealth[length=1.3mm]}-{Stealth[length=1.3mm]},dashed,line width=.4pt},
  sbip/.style={sbi,line width=.65pt,draw=optblue},
  sbir/.style={sbi,line width=.65pt,draw=failred},
  sdirr/.style={-{Stealth[length=1.3mm]},line width=.65pt,draw=failred}
}
{\small
$\phi=(x_1\vee\neg x_2\vee x_3)\wedge(\neg x_1\vee x_2\vee x_3)$\par
\textcolor{optblue}{\rule[.55ex]{1em}{.7pt}}\,Selected path\qquad\textcolor{failred}{Conflict}\par}
\smallskip
\begin{tikzpicture}[x=1.34cm,y=1cm]
\node[spick] (R0) at (0,0) {$N_2$};
\node[sb,draw=optblue,fill=optpale] (R1) at (2,0) {$R_1$};
\node[sb,draw=optblue,fill=optpale] (R2) at (4,0) {$R_2$};
\node[sb,draw=optblue,fill=optpale] (R3) at (6,0) {$R_3$};
\node[sb,draw=optblue,fill=optpale] (R4) at (8,0) {$R_4$};
\node[sv] (Y) at (10,0) {$Y$};
\node[spick] (T1) at (1,.6) {$T_1$};\node[sv] (F1) at (1,-.6) {$F_1$};
\node[spick] (T2) at (3,.6) {$T_2$};\node[sv] (F2) at (3,-.6) {$F_2$};
\node[sv] (T3) at (5,.6) {$T_3$};\node[spick] (F3) at (5,-.6) {$F_3$};
\node[spick] (V11) at (7,0) {$x_1$};\node[sbad] (V12) at (7,.9) {$\neg x_2$};\node[sv] (V13) at (7,-.9) {$x_3$};
\node[sv] (V21) at (9,.9) {$\neg x_1$};\node[spick] (V22) at (9,0) {$x_2$};\node[sv] (V23) at (9,-.9) {$x_3$};
\foreach \l/\q/\r in {R0/T1/R1,R0/F1/R1,R1/T2/R2,R1/F2/R2,R2/T3/R3,R2/F3/R3,R3/V11/R4,R3/V12/R4,R3/V13/R4,R4/V21/Y,R4/V22/Y,R4/V23/Y}{
  \draw[sbi,draw=black!40] (\l)--(\q);\draw[sbi,draw=black!40] (\q)--(\r);}
\foreach \l/\q/\r in {R0/T1/R1,R1/T2/R2,R2/F3/R3,R3/V11/R4,R4/V22/Y}{
  \draw[sbip] (\l)--(\q);\draw[sbip] (\q)--(\r);}
\foreach \x/\t in {1/{$x_1$},3/{$x_2$},5/{$x_3$},7/{clause $1$},9/{clause $2$}}{
  \node[font=\scriptsize,text=black!60] at (\x,-1.45) {\t};}
\node[sv] (A) at (-1.2,1.9) {$A$};
\node[sv] (N1) at (0,1.9) {$N_1$};
\node[sv] (Be) at (3,1.9) {$B_e$};
\node[sv] (Ce) at (7,1.9) {$C_e$};
\draw[sbir] (A)--(N1);
\draw[sbir] (N1)--(Be);
\draw[sbir] (Be)--(Ce);
\draw[sbir] (Ce) to[out=0,in=100] (Y);
\draw[sdirr] (N1)--(R0);
\draw[sdirr] (Be)--(T2);
\draw[sdirr] (Ce)--(V12);
\end{tikzpicture}
\endgroup
\caption{The 3-SAT reduction for one formula. Stages are connected in series from $N_2$ to $Y$ by bidirected edges; a simple path chooses $T_i$ or $F_i$ at variable stage $i$ and one occurrence at each clause stage, where clause-stage vertices $V_{j,k}$ are labeled by their literals. The blue path chooses $T_1,T_2,F_3$, the occurrence $x_1$ in clause $1$ and $x_2$ in clause $2$; each occurrence agrees with the chosen value, and a valid set contains all its vertices. Choosing $\neg x_2$ in clause $1$ instead (red) conflicts with $T_2$: the occurrence $e=(1,2)$ has the gadget $N_1\leftrightarrow B_e\leftrightarrow C_e\leftrightarrow Y$ with $B_e\to T_2$ and $C_e\to V_e$, and conditioning on $N_2$, $T_2$ and $V_e$ activates the colliders $N_1$, $B_e$, $C_e$ and opens the red path from $A$ to $Y$. The gadgets of the other five occurrences, the parent $L$ of $A$ and the edge $A\to Y$ are not drawn. In the full DAG $\gG_\phi$, each bidirected edge is replaced by its own hidden root with the two endpoints as children.}
\label{fig:complexity}
\end{figure}

For hardness, take a 3-CNF formula $\phi$ with $p\ge1$ variables and $m\ge1$ clauses \citep{karp1972}. Repeated literals have distinct occurrence vertices. We first specify an ADMG $\gD_\phi$ on the observed vertices, and then construct a full DAG with this latent projection.

\paragraph{Construction.}
The variable and clause stages and the conflicting pairs below follow the reduction of \citet[Thm.~1 and Fig.~2]{kovac2013} from 3-SAT to paths that avoid forbidden pairs: one choice at each stage corresponds to a path through the stages, and each literal occurrence is paired with the inconsistent choice of its variable. Introduce distinct boundaries $R_0=N_2,R_1,\ldots,R_{p+m}=Y$. Variable stage $i$ has two choices $T_i,F_i$; clause stage $p+j$ has three choices $V_{j,1},V_{j,2},V_{j,3}$. Each choice $Q$ at stage $i$ has edges
\[
 R_{i-1}\leftrightarrow Q\leftrightarrow R_i.
\]
Call these vertices the serial part. Add fresh $L,A,N_1$ and edges
\[
 L\to A\to Y,\qquad A\leftrightarrow N_1,\qquad N_1\to N_2.
\]
For each occurrence $e=(j,k)$ put $V_e=V_{j,k}$. Its inconsistent variable choice $U_e$ is $F_i$ if the occurrence is $x_i$, and $T_i$ if it is $\neg x_i$. Introduce fresh $B_e,C_e$ with
\[
 N_1\leftrightarrow B_e\leftrightarrow C_e\leftrightarrow Y,
 \qquad B_e\to U_e,\qquad C_e\to V_e.
\]
There are no other edges. \Cref{fig:complexity} shows the construction for $\phi=(x_1\vee\neg x_2\vee x_3)\wedge(\neg x_1\vee x_2\vee x_3)$. {Kov\'a\v{c} forbids the pair of an occurrence and its inconsistent choice directly. Here adjustment validity forbids the pair $U_e,V_e$. Both members activate the colliders $B_e,C_e$, and $N_2$, a required vertex of every path from $N_2$ through the serial part, activates $N_1$, so a set that contains $N_2$ and both members opens the non-causal path $A\leftrightarrow N_1\leftrightarrow B_e\leftrightarrow C_e\leftrightarrow Y$ and is not valid.}

To obtain the full DAG $\gG_\phi$, keep every directed edge and replace each bidirected edge $X\leftrightarrow X'$ by a distinct hidden root $U_{XX'}$ with children $X,X'$. No hidden-to-hidden arrows are added. The observed graph has $3p+10m+4$ vertices, $4p+15m+1$ bidirected edges and $6m+3$ directed edges. Therefore $\gG_\phi$ has $7p+25m+5$ vertices and $8p+36m+5$ arrows, linear in the formula size.

The graph is acyclic. Its latent projection is exactly $\gD_\phi$: every hidden vertex is an isolated root apart from its two outgoing arrows, so it creates precisely its designated bidirected edge and no observed directed edge. The only directed $A$--$Y$ path is $A\to Y$, and $Y$ is a sink. Both forbidden sets are consequently $\{A,Y\}$. Proper back-door deletion removes only $A\to Y$, and replacing each bidirected edge by its hidden root preserves separation after that deletion. Thus $\gG_\phi$ and $\gD_\phi$ have the same valid adjustment sets.

\paragraph{The sets $\Or$, $\bC$ and $\bN_0$.}
In $\gD_\phi$, $\bW=\{Y\}$, $\bL=\{L\}$ and $\bP_0=\varnothing$. Any non-causal path from $A$ starts with $A\leftrightarrow N_1$: $L$ is a leaf, and $A\to Y$ is the causal path. A continuation through $N_1\to N_2$ encounters the unconditioned sink collider $N_2$; a continuation through $N_1\leftrightarrow B_e$ encounters the unconditioned collider $N_1$. Hence both $\varnothing$ and $\{L\}$ are valid.

The same argument separates $A$, unconditionally and given $L$, from the serial vertices other than $N_2,Y$ and from all vertices $B_e,C_e$. A path starting through $A\to Y$ is blocked at the unconditioned sink collider $Y$. In contrast, $A\leftrightarrow N_1$ and $A\leftrightarrow N_1\to N_2$ are open. All these vertices are bidirectedly reachable from $Y$ through each other, using a serial suffix or $Y\leftrightarrow C_e\leftrightarrow B_e$. Therefore $\bC$ consists of exactly these vertices, $\Or=\bC$, and $\bN_0=\{N_1,N_2\}$.
The only observed parents added by the construction are $B_e,C_e$, already in $\bC$. Since $(A\Perp \bC)_{\gD_\phi}$, graphical weak union gives $(A\Perp O\mid\Or\setminus\{O\})_{\gD_\phi}$ for every $O\in\Or$. Runge's original Condition II thus holds. Also the observed ancestral subgraph has vertices $\{L,A,Y\}$ and yields $\Os=\varnothing$ by \cref{thm:construction}, so containment is strict.

\paragraph{Paths considered in Condition I.}
A path starting at $N_1$ must be $N_1\leftrightarrow B_e\leftrightarrow C_e\leftrightarrow Y$ for some $e$. It cannot use $A\notin \bC$ or a directed edge. Its required vertices activate every internal vertex of the {collider} path $A\leftrightarrow N_1\leftrightarrow B_e\leftrightarrow C_e\leftrightarrow Y$ under every extension. Hence these paths cannot be contained in a valid set.

A path starting at $N_2$ must remain in the serial part until $Y$, because no bidirected edge connects that part to {any $B_e$ or $C_e$} before $Y$. {Every such path passes through every boundary $R_i$.} A simple path therefore chooses one variable value at each variable stage and one occurrence at each clause stage, together with all internal boundaries. These exhaust the remaining paths.

\paragraph{Violating paths and satisfying assignments.}
Let $\bQ$ be the required vertices of a serial path from $N_2$ to $Y$. We show that $\bQ$ has a valid containing set exactly when no occurrence $e$ has both $U_e,V_e\in \bQ$. If both are selected, conditioning on $U_e,V_e$ activates $B_e,C_e$, and the required vertex $N_2$ activates $N_1$. Thus every containing set opens $A\leftrightarrow N_1\leftrightarrow B_e\leftrightarrow C_e\leftrightarrow Y$. Adding conditioned vertices cannot block this {collider} path.

Conversely, when no such pair is selected, put
\[
 \bZ_{\bQ}=\{L,N_1\}\cup \bQ\cup\{B_e:U_e\in \bQ\}\cup\{C_e:V_e\in \bQ\}.
\]
It avoids $A,Y$. A path starting $A\leftrightarrow N_1\to N_2$ is blocked by the conditioned noncollider $N_1$. After $A\leftrightarrow N_1\leftrightarrow B_e$, a continuation through $B_e\to U_e$ is blocked either at the conditioned noncollider $B_e$ if $U_e$ was selected, or at the unconditioned sink collider $U_e$ otherwise. This also prevents {passing from the pair $B_e,C_e$ of one occurrence to that of another} through a shared variable choice. For a continuation through $B_e\leftrightarrow C_e$, unselected $U_e$ leaves $B_e$ {not activated}. Selected $U_e$ forces $V_e$ unselected, so continuing to $Y$ is blocked at $C_e$, and continuing through $C_e\to V_e$ is blocked at the sink collider $V_e$. These exhaust the possibilities. The leaf $L$ cannot lead to $Y$ without revisiting $A$. Hence $\bZ_{\bQ}$ is valid.

A consistent variable choice and one consistent occurrence per clause exist exactly when $\phi$ is satisfiable. Thus $\phi$ is satisfiable exactly when Condition I fails for $\gG_\phi$. This proves NP-hardness for one treatment. For any fixed treatment count, add the requisite number of isolated observed vertices to the treatment set. No new path reaches $Y$, and the added vertices cannot be adjusted for. The valid sets, {the sets $\Or$ and $\Os$}, and Conditions I and II are unchanged. This proves hardness for each fixed positive treatment count.
\end{proof}

The reduction always satisfies Condition II, so by \cref{thm:common} a uniformly optimal set exists exactly when $\phi$ is unsatisfiable. Since Condition II is a single separation test, deciding existence is coNP-complete. The {single-treatment} reduction also shows that hardness persists when every hidden vertex is a root with two observed children, $A\to Y$ is the only causal path, the empty set and one designated singleton are valid adjustment sets, $\Os=\varnothing\subsetneq\Or$, and Condition II holds.

\subsection{The Hidden-Cut Algorithm}
\label[appendix]{app:hidden}

The initial validity check in \cref{alg:hidden-cut} tests whether $\Zc\ne\varnothing$ by \cref{lem:completion}. The algorithm builds the terminal graph and searches for cuts in $\mathcal G_\star$ after this check succeeds.

\subsubsection{Reducing the Hidden Vertices}
\label[appendix]{app:hidden-reduction}

Each hidden vertex of $\gG$ reaches a set of observed vertices by directed paths whose internal vertices are hidden. We call the maximal such sets with at least two members the \emph{retained sets}. The DAG $\mathcal G_\star$ keeps the observed vertices and the directed edges of $\gD$ and adds one hidden root for each retained set, with arrows to its members \citep{evans2016}.

Every bidirected edge of $\gD$ has a hidden common ancestor that reaches both endpoints through hidden vertices. Conversely, two observed vertices reached in this way from the same hidden vertex form a bidirected edge in $\gD$. Take the last common hidden vertex of the two directed paths to obtain a hidden fork. Every such set with at least two members lies in a retained set. Thus $\mathcal G_\star$ projects to $\gD$. The retained sets each arise from an original hidden vertex, so $h_\star\le h$. Directed searches and pairwise inclusion tests take polynomial time.

By \cref{lem:projection}, after the initial {validity} check the {projected} adjustment criterion in $\gD$ characterizes validity in $\gG$. In $\mathcal G_\star$ directed paths starting at $\bA$ stay observed, and no hidden root is a descendant of a proper causal vertex. Its forbidden set is therefore $\bF_{\gD}$, which can be smaller than $\bN\cap\bF_{\gG}$. Deleting the first arrows of proper causal paths in $\mathcal G_\star$ removes only observed arrows and leaves all hidden forks intact. Its proper back-door graph thus projects to the proper back-door graph of $\gD$. By the constructive back-door criterion and preservation of separation under latent projection, $\mathcal G_\star$ and $\gG$ have the same valid sets. The proofs of \cref{prop:terminal-graph} and \cref{lem:terminal-cuts} hold for any DAG with its own forbidden set, so the cut search applies them to $\mathcal G_\star$, whose valid sets are those of $\gG$.

\subsubsection{Condition I on the Terminal Graph}
\label[appendix]{app:terminal-graph}

\RestateTerminalGraph*

\begin{proof}

By \cref{lem:completion}, a set $\bQ\subseteq\bN\setminus\bF_{\gG}$ lies in a valid set if and only if $\Gamma(\bQ)$ is valid. We express this test on the set $\bT$ of \emph{terminals}, the hidden vertices together with $\bA$ and $Y$. For $Q\in\bN\setminus\bF_{\gG}$, put
\[
 \mathcal M_0=(\gH[\An(\bA,Y)_{\gH}])^{\mathrm m}\setminus(\bN\setminus\bF_{\gG}),
 \qquad \mathcal M_{Q}=(\gH[\An(Q)_{\gH}])^{\mathrm m}\setminus(\bN\setminus\bF_{\gG}),
\]
where each graph loses only the observed vertices outside $\bF_{\gG}$ that it contains. Every vertex of $\mathcal M_Q$ is hidden or a treatment. An observed ancestor of $Q$ in $\bF_{\gG}$ outside $\bA$ would put $Q$ in $\bF_{\gG}$. Replace each component of $\mathcal M_0$ by a clique on its terminals, keeping isolated terminals, and call the resulting edges the \emph{baseline edges} $\bE_0$. Let $\bE_Q$ be the edges of $\mathcal M_Q$. Moralization distributes over unions of ancestral sets because every edge comes from a child and its parents within one such set. Deleting the observed vertices outside $\bF_{\gG}$ from the moral graph of $\gH[\An(\bA,Y,\bQ)_{\gH}]$ deletes exactly $\Gamma(\bQ)$. {Separation in the ancestral moral graph (\cref{app:validity})} therefore gives
\begin{equation}\label{eq:terminal-feasible}
 \exists \bZ\in\Zc:\bQ\subseteq \bZ
 \quad\Longleftrightarrow\quad
 \text{no vertex of }\bA\text{ is connected to }Y\text{ in }
 \Bigl(\bT,\bE_0\cup\bigcup_{Q\in \bQ}\bE_{Q}\Bigr).
\end{equation}
The right-hand graph is the terminal graph $\mathcal T(\bQ)$, so \cref{eq:terminal-feasible} is \cref{prop:terminal-graph}(i). Condition I fails exactly when, for some path of Condition I, a valid set contains its vertices other than $W$, and these vertices lie outside $\bF_{\gG}$. Applying \cref{eq:terminal-feasible} to them gives \cref{prop:terminal-graph}(ii). The argument does not assume that hidden vertices are roots.

\end{proof}

\subsubsection{Valid Sets from Hidden Cuts}
\label[appendix]{app:hidden-cuts}

A \emph{hidden cut} is a map $\tau:\bT\to\{0,1\}$ with {$\tau(A_i)=0$ for all $A_i\in\bA$} and $\tau(Y)=1$ such that no baseline edge joins the two sides. It defines
\begin{equation*}
 \bZ_\tau=\{Q\in\bN\setminus\bF_{\gG}:\tau(U)=\tau(U')\text{ for every edge }UU'\in\bE_Q\}.
\end{equation*}
Since $\tau$ is constant on $\bA$, the hidden cuts do not change when the treatment terminals are merged into one terminal of $(\bT,\bE_0)$. The merge is made in the terminal graph only. Merging the treatments in $\gG$ before forming the proper back-door graph and the moral graphs would change which directed paths are proper. With $A_1\to V_1\to V_2\to A_2$, it would also create a directed cycle.
We call a valid set \emph{maximal} if no other valid set strictly contains it.

\begin{lemma}[Valid sets from hidden cuts]\label{lem:terminal-cuts}
Every $\bZ_\tau$ is valid and satisfies $\Gamma(\bZ_\tau)=\bZ_\tau$, and every valid adjustment set is contained in some $\bZ_\tau$. Hence every maximal valid set is one of the sets $\bZ_\tau$.
\end{lemma}

\begin{proof}
If $Q'\notin\bF_{\gG}$ is an observed ancestor of $Q$ in $\gH$, then $\bE_{Q'}\subseteq\bE_Q$. If $Q\notin\bF_{\gG}$ is an observed ancestor of a treatment or of $Y$, then $\mathcal M_Q$ is a subgraph of $\mathcal M_0$, so its edges join terminals of one baseline clique. Thus $\bZ_\tau$ is closed under $\Gamma$, and \cref{eq:terminal-feasible} proves its validity. Conversely, let $\bZ$ be valid. By \cref{eq:terminal-feasible}, the terminal graph with the edges $\bE_0$ and $\bE_Q$ for $Q\in\bZ$ separates $\bA$ and $Y$. Putting the component of $Y$ on side one and all other components on side zero gives a hidden cut $\tau$ with $\bZ\subseteq\bZ_\tau$.
\end{proof}

We call the connected components of $(\bT,\bE_0)$ \emph{baseline components}, and those that contain neither a treatment nor $Y$ \emph{free}. Terminals joined by baseline edges share a side, so a hidden cut is constant on each baseline component and is determined by the sides of the free baseline components. Each free component contains a hidden vertex, since all observed terminals are fixed.

\subsubsection{Correctness and Running Time}
\label[appendix]{app:hidden-correctness}

\RestateHiddenCut*

For the cut search in $\mathcal G_\star$, let $\bV_{\rm I}=\bC\cup\bN_0$ be the vertices tested on paths of Condition I.

\begin{proposition}[Vertices on paths of Condition I]\label{prop:relevant}
Condition I fails if and only if, for some hidden cut $\tau$, a vertex of $\bN_0\cap\bZ_\tau$ is joined to $\bW$ by a bidirected path with all internal vertices in $\bC\cap\bZ_\tau$.
\end{proposition}

\begin{proof}
The required vertices of a violating path lie in $\bV_{\rm I}$ and in one valid set. By \cref{lem:terminal-cuts}, some hidden cut $\tau$ has them all in $\bZ_\tau$. Conversely, the required vertices of such a path are contained in the valid set $\bZ_\tau$.
\end{proof}

Since the required vertices lie in $\bV_{\rm I}$, only the edge sets $\bE_Q$ with $Q\in\bV_{\rm I}$ are needed to decide which of them lie in $\bZ_\tau$.

\begin{proof}[Proof of \cref{thm:hidden}]
By \cref{lem:completion}, the initial test that $\Gamma(\varnothing)$ is valid succeeds exactly when a valid adjustment set exists. By \cref{app:hidden-reduction,eq:terminal-feasible}, in $\mathcal G_\star$ this is equivalent to the baseline component of $Y$ containing no treatment. A failed validity or Condition II check correctly returns \textsc{None}. If both checks pass, \cref{prop:relevant} shows that the loop finds a violating path exactly when Condition I fails, again justifying \textsc{None}. If the loop finishes without finding a path, \cref{thm:common} and the definition of $\Ec$ show that the returned set $\Or$ is the smallest uniformly optimal set.
\end{proof}

\paragraph{Running time.}
Each free baseline component of the reduced graph contains a hidden root, so the algorithm considers at most $2^{h_\star}$ hidden cuts. Constructing the proper back-door graphs, the projection, the reduced DAG, the sets in \cref{sec:constructions,sec:existence}, and the moral graphs takes polynomial time. Computing the relevant part of $\bZ_\tau$ and testing reachability also take polynomial time per cut. Thus \cref{alg:hidden-cut} runs in $O(2^{h_\star}\operatorname{poly}(|\gG|))$ time. Processing one cut at a time uses polynomial space.

Write $\mathcal T$ for the terminal graph $\mathcal T(\bV_{\rm I})$ of \cref{sec:hidden-cut},
\[
 \mathcal T=\Bigl(\bT,\ \bE_0\cup\bigcup_{Q\in\bV_{\rm I}}\bE_Q\Bigr).
\]
\begin{proposition}[Component reduction]\label{prop:components}
Let $\bT_Y$ be the component of $Y$ in $\mathcal T$. If $\bT_Y\cap\bA=\varnothing$, the cut with $\bT_Y$ on side one and all other terminals on side zero puts every vertex of $\bV_{\rm I}$ in $\bZ_\tau$. Otherwise it suffices to enumerate the cuts that are zero outside $\bT_Y$.
\end{proposition}

\begin{proof}
Each baseline or labeled edge used in $\mathcal T$ lies within one of its components. If $\bT_Y$ contains no treatment, the stated cut respects every edge in $\mathcal T$. Otherwise, {take an arbitrary cut $\tau$, keep its values inside $\bT_Y$ and set all other values to zero to obtain $\tau'$}. This preserves the fixed sides and all baseline equalities. {Every $Q\in\bV_{\rm I}\cap\bZ_\tau$ lies in $\bZ_{\tau'}$,} since each edge in $\bE_Q$ either keeps its endpoints' values or has both values set to zero. Thus the reduced cuts detect every violation of Condition I detected by the full search.
\end{proof}

The reduced cuts suffice for Condition I. Counting maximal valid sets still uses all hidden cuts. If $\bT_Y$ meets $\bA$, the baseline component of $Y$ must contain a hidden vertex: it contains no treatment by the initial {validity} check, and no labeled edge touches $Y$. Since every free baseline component contains a hidden vertex, at most $h_\star-1$ free components remain inside $\bT_Y$. Therefore one cut suffices when $\bT_Y$ contains no treatment, and at most $2^r$ cuts are needed otherwise, where $r\le h_\star-1$ is the number of its free baseline components.

\begin{corollary}[A valid set for a found path]\label{cor:witness}
Let $\bQ$ consist of the vertices of a path detected in the loop of \cref{alg:hidden-cut}, except its end vertex in $\bW$. Then $\Gamma(\bQ)$ is a valid adjustment set that contains $\bQ$.
\end{corollary}

\begin{proof}
The hidden cut of the path gives a valid set $\bZ_\tau\supseteq\bQ$, and \cref{lem:completion} applies.
\end{proof}

\subsubsection{Number of Maximal Valid Sets}

\begin{proposition}[Number of maximal valid sets]\label{prop:maximal}
The number of maximal valid sets is at most one for $h=0$ and at most $2^{h-1}$ for $h\ge1$. The bound is attained for every $h\ge1$, and hidden vertices need not be roots. One can generate at most that many valid sets such that every valid set is contained in a generated set.
\end{proposition}

\begin{proof}
If the baseline component of $Y$ contains a hidden vertex, at most $h-1$ hidden vertices lie in free components, and there are at most $2^{h-1}$ hidden cuts. Otherwise that component is $\{Y\}$, and no edge of any $\bE_Q$ touches $Y$, because its endpoints are hidden vertices or treatments. The cut with only $Y$ on side one then gives $\bZ_\tau=\bN\setminus\bF_{\gG}$, which is the unique maximal valid set. This case covers $h=0$. With \cref{lem:terminal-cuts}, this proves the bound, and the sets $\bZ_\tau$ are the generated sets.

For one treatment, the following graphs attain the bound. For $h\ge1$, use hidden vertices $U_0,U_1,\ldots,U_{h-1}$, observed vertices $A,Y,X_i,X'_i$, and arrows
\[
 A\to Y,\qquad U_0\to Y,\qquad
 A\to X_i\leftarrow U_i\to X'_i\leftarrow U_0
 \quad (1\le i<h).
\]
Every $X_i,X'_i$ lies outside $\bF_{\gG}$. A set is valid exactly when it contains at most one vertex of each pair $\{X_i,X'_i\}$. Selecting both opens
$A\to X_i\leftarrow U_i\to X'_i\leftarrow U_0\to Y$.
If no pair is selected together, every non-causal $A$--$Y$ path is blocked: after leaving $A$ through $X_i$, the {path} to $U_0$ requires both colliders $X_i,X'_i$ to be activated. Their only descendants are themselves. A {path} leaving $U_0$ for another pair cannot reach $Y$ without returning to $U_0$ or $A$. Thus maximal valid sets choose exactly one member of each pair, giving $2^{h-1}$. When $h=1$ there are no pairs, and the empty set is the unique maximal valid set. Adding isolated observed treatment vertices preserves these valid sets, so the bound is attained for any fixed positive number of treatments.
\end{proof}

\subsection{Polynomial-Time Test for SSR's Set}
\label[appendix]{app:ssr-test}

By \cref{lem:completion}, the question for SSR's set needs one validity test for each N-node.

\begin{corollary}[Polynomial test of whether $\Os$ is uniformly optimal]
\label{cor:ssr}
If $\Os\ne\Or$, the set $\Os$ is not uniformly optimal. If $\Os=\Or$, it is uniformly optimal if and only if
\[
\Gamma(N)\notin\Zc\quad\text{for all }N\in\bN_0\setminus\bF_{\gG}.
\]
Thus whether $\Os$ is uniformly optimal is decided in time polynomial in the size of $\gG$.
\end{corollary}

\begin{proof}
If $\Os\ne\Or$, \cref{thm:common} gives $\Os\notin\Uc_{\rm NP}$. If $\Os=\Or$, \cref{thm:construction} gives $\bC\subseteq \bK$, and Condition II holds because $\Or\setminus\Os=\varnothing$. For any N-node $N\in \bN_0$, its bidirected edge to $\bW\cup\bC$ and a defining path of its neighbor in $\bC$ give a path to $\bW$ with all internal vertices in $\bC$. Every such internal vertex belongs to $\Gamma(N)$ because it is an ancestor of a treatment or $Y$ outside $\bF_{\gG}$. Thus Condition I fails exactly when some $N\in\bN_0\setminus\bF_{\gG}$ has valid $\Gamma(N)$. This is one test of equality and at most $|\bN_0|$ tests of validity after $\Or$ and $\Os$ are computed, all in time polynomial in the size of $\gG$.
\end{proof}

\end{document}